\documentclass[10pt,twocolumn,letterpaper]{article}
\usepackage[pagenumbers]{cvpr}
\usepackage[T1]{fontenc}

\newcommand{\papertitle}{Test-Time Self-Supervised Learning\\
for Motion Diffusion from Occluded Videos}

\usepackage{algorithm}
\usepackage{algpseudocode}
\usepackage{placeins}
\usepackage{multirow}
\usepackage{siunitx}

\definecolor{cvprblue}{rgb}{0.21,0.49,0.74}
\usepackage[pagebackref,breaklinks,colorlinks,allcolors=cvprblue]{hyperref}
\hypersetup{
    pdftitle={Test-Time Self-Supervised Learning for Motion Diffusion from Occluded Videos},
    pdfauthor={Zihao Wu, Bohan Zeng, Kuo Wang, Yifan Dai, Yuran Wang, Daili Hua, Chengzhuo Tong, Yuanxing Zhang, Wentao Zhang}
}

\title{\papertitle}
\author{%
    {\normalsize Zihao Wu\textsuperscript{1}, Bohan Zeng\textsuperscript{1}, Kuo Wang\textsuperscript{2}, Yifan Dai\textsuperscript{3}, Yuran Wang\textsuperscript{1},}\\[2pt]
    {\normalsize Daili Hua\textsuperscript{1}, Chengzhuo Tong\textsuperscript{1}, Yuanxing Zhang\textsuperscript{2}, Wentao Zhang\textsuperscript{1}}\\[5pt]
    {\normalsize \textsuperscript{1}Peking University, \textsuperscript{2}KlingAI Research, \textsuperscript{3}Shanghai Jiao Tong University}%
}

\begin{document}
\twocolumn[{%
    \renewcommand\twocolumn[1][]{#1}%
    \maketitle
    \vspace{-24pt}
    \begin{minipage}{\textwidth}
    \centering
    \captionsetup{hypcap=false}
    \includegraphics[width=\linewidth]{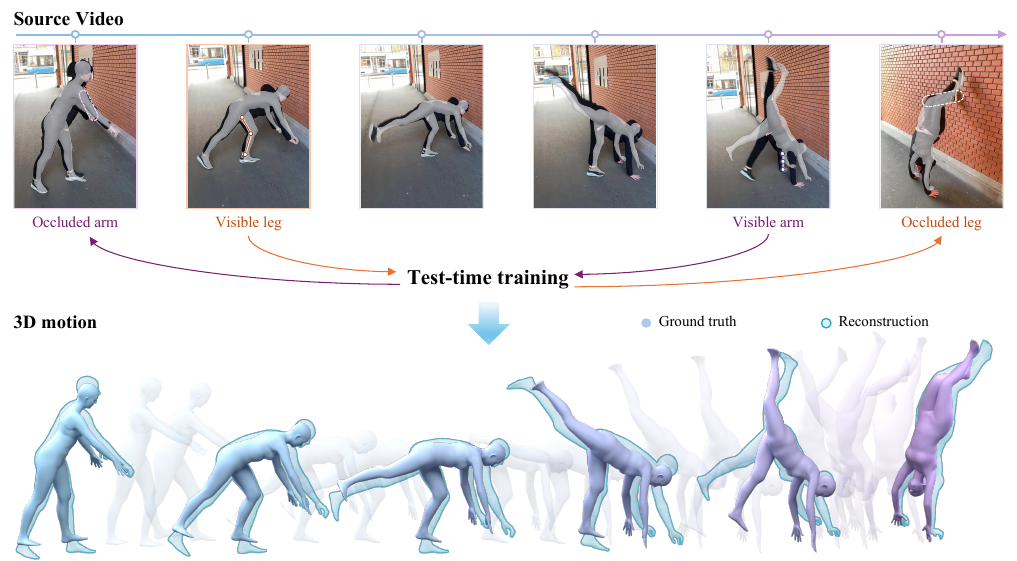}
    \captionof{figure}{\textbf{Learning from visible evidence to reconstruct occluded motion.}
    Reliable video observations supervise fast-weight updates in a pretrained motion diffusion model to refine occluded poses.
    The example shows our TTT-enhanced GENMO on EMDB, with ground truth overlaid only for reference.
    Colored links show the learning principle, while predictions use separately adapted 120-frame windows.}
    \label{fig:teaser}
\end{minipage}
\vspace{1em}

}]
\begin{abstract}
Occlusions in monocular video leave 3D human motion underconstrained, even when pretrained diffusion models provide plausible completions.
A limb hidden in one interval may be reliably visible elsewhere in the same video.
We propose a test-time training (TTT) framework for motion diffusion that turns these observations into a self-supervised recovery objective.
We mask the limb in RGB frames where it is reliably visible and use 2D locations estimated before masking to supervise its projected reconstruction from the remaining evidence.
The recovery loss updates video-specific low-rank fast weights in the motion denoiser while keeping its pretrained parameters frozen, after which the updated model reconstructs the original video.
During training, second-order meta-learning fits a shared update basis using paired 3D motion to supervise reconstruction after the self-supervised updates.
Compared with their frozen baselines, DuoMo and GENMO with test-time updates achieve lower mean vertex error in masked regions on BEDLAM and higher pose accuracy in EMDB-1 windows with known cameras.
\mbox{\urlstyle{same}Code: \url{https://github.com/zihaowu25/MotionTTT}}
\par
\end{abstract}

\begingroup
\setlength{\parskip}{0pt}
\makeatletter
\def\cvprsection{\@startsection{section}{1}{\z@}
  {-10pt}{7pt}{\large\bf}}
\renewcommand\paragraph{\@startsection{paragraph}{4}{\z@}
  {3pt}{-1em}{\normalfont\normalsize\bfseries}}
\makeatother
\vspace*{6.2pt}
\section{Introduction}
\label{sec:intro}

Reconstructing complete three-dimensional human motion from monocular video supports motion analysis, character animation, and digital human creation, but occlusion leaves parts of the movement unobserved.
These tasks require motion that matches the recorded subject, including body configurations that are not directly visible, so an anatomically plausible completion can still be inaccurate.

Motion priors learned from capture data~\cite{mahmood2019amass,rempe2021humor,shi2023phasemp} and recent diffusion and masked models~\cite{zhang2024rohm,li2025genmo,wang2026duomo,qian2026moro,huang2026freqmotion} recover plausible sequences from incomplete video observations, while observation-based guidance improves their agreement with image evidence~\cite{stathopoulos2024scorehmr,wang2026duomo}.
Unfamiliar movements and occlusion patterns can nevertheless create out-of-distribution (OOD) test conditions in which the learned prior and available evidence leave the missing pose ambiguous.
Within the same video, body regions hidden during one interval may be reliably observed at another, providing evidence for learning corrections specific to that video.

Test-time training (TTT)~\cite{sun2020ttt} offers a way to exploit this evidence by learning from test inputs through self-supervision, and human reconstruction methods already adapt mesh regressors and motion priors to individual videos~\cite{nam2023cycleadapt,lal2025stride}.
Applying this principle to motion diffusion requires connecting supervision on visible body regions to corrections in unobserved three-dimensional motion.
Projection ambiguity and observation noise limit what these targets specify, while the denoiser jointly generates the body sequence, making both the recovery task and its parameter update space important to this transfer.

We propose a test-time self-supervised learning framework for video-conditioned motion diffusion that learns generator corrections from the current video's reliable observations, as illustrated in \cref{fig:teaser}.
To obtain recovery supervision, we mask reliably observed RGB regions and recompute their visual conditions, so that the saved two-dimensional estimates supervise reconstruction from reduced visual evidence.
Gradients of a geometric recovery objective pass through diffusion sampling and projection to low-rank fast weights inside the frozen backbone, which then reconstructs the original occluded input.
During training, we learn a shared basis for these updates through second-order meta-learning, using paired three-dimensional labels to evaluate reconstruction after the same two-dimensional self-supervised procedure.

Experiments with DuoMo~\cite{wang2026duomo} and GENMO~\cite{li2025genmo} show pose improvements under controlled BEDLAM occlusions and on windowed EMDB videos.
The learned basis adds hidden-region gains for DuoMo and primarily improves GENMO outside the mask on the BEDLAM development set. Our contributions are:
\begin{itemize}
    \item We propose a video-specific self-supervised training framework for motion diffusion that constructs recovery tasks from reliable video observations and learns low-rank fast weights within a frozen motion denoiser.
    \item We introduce a meta-training formulation for the shared update basis that learns the update space by differentiating post-update three-dimensional reconstruction loss through two-dimensional self-supervised updates.
    \item We demonstrate that video-specific self-supervision improves occluded-region reconstruction on BEDLAM and pose accuracy on windowed EMDB videos with DuoMo and GENMO, with paired comparisons separating the effects of test-time updates from basis learning.
\end{itemize}

\section{Related Work}
\label{sec:related}

\paragraph{Generative human motion reconstruction.}
Human reconstruction combines visual and camera modeling~\cite{kocabas2021pare,goel2023humans4d,patel2025camerahmr,wang2025prompthmr} with temporal context~\cite{shin2024wham,gvhmr2024,wang2024tram} and motion priors~\cite{yuan2022glamr,ye2023slahmr}.
Diffusion models address inter-frame dynamics~\cite{zheng2025diffmesh} and coupled trajectory--pose recovery~\cite{zhang2024rohm}, with GENMO~\cite{li2025genmo} unifying estimation and generation and DuoMo~\cite{wang2026duomo} connecting camera- and world-space reconstruction.
MoRo~\cite{qian2026moro} and FreqMotion~\cite{huang2026freqmotion} address occlusion through masked modeling and frequency-domain denoising, respectively.
Training also explores video-feature transfer~\cite{xu2026dreamhmr} and preference alignment~\cite{shen2025adhmr}.
While observation fitting optimizes sampling, noise, or motion under fixed diffusion priors~\cite{stathopoulos2024scorehmr,karunratanakul2024dno,qiu2026dimo}, we learn residual fast weights within pretrained DuoMo and GENMO, preserving their original parameters.

\paragraph{Test-time learning for human reconstruction.}
Test-time human reconstruction uses geometric and bilevel objectives~\cite{zhang2020iso,guan2021boa,guan2023dynaboa}, augmentation~\cite{weng2022dapa}, semantic guidance~\cite{lin2025semantics}, observation reliability~\cite{lin2026practical}, structural correction~\cite{bidulka2025escape}, and long-term adaptation~\cite{ottpa2026}.
CycleAdapt~\cite{nam2023cycleadapt} alternates updates of a mesh regressor and a motion denoiser using three-dimensional pseudo-targets and masked pose recovery, while STRIDE~\cite{lal2025stride} adapts a motion prior from noisy three-dimensional estimates with kinematic and temporal constraints.
Our RGB masking and condition re-extraction let saved two-dimensional estimates supervise fast weights in the motion denoiser.
Meta-HMR~\cite{nie2024metahmr} learns a regressor initialization for test-time optimization, while our meta-training~\cite{finn2017maml} learns a residual update basis from post-update three-dimensional reconstruction.

\paragraph{Test-time training and fast weights.}
Test-time learning includes self-supervised TTT~\cite{sun2020ttt,gandelsman2022tttmae}, transfer analysis~\cite{liu2021tttpp}, entropy-based adaptation~\cite{wang2021tent}, and video-stream updates~\cite{wang2025tttvideo}.
Fast-weight mechanisms support sequence memory~\cite{sun2025tttlayers,zhang2026lact}, updates of existing FFN output projections for language modeling~\cite{feng2026inplacettt}, and video diffusion~\cite{dalal2025oneminute}, with related state updates in recurrent reconstruction~\cite{chen2026ttt3r,chen2026human3r}.
WAM-TTT~\cite{feng2026wamttt} combines video prediction and meta-trained key--value memory for robot control, while Diffusion-TTA~\cite{prabhudesai2023diffusiontta} uses diffusion likelihood to adapt discriminative predictions.
We use reliable two-dimensional body observations as recovery targets, with gradients passing through motion generation and geometric projection to update fast weights.
The denoiser then reconstructs the original video, using these updates to recover occluded motion.

\par
\endgroup
\section{Method}
\label{sec:method}

\begin{figure*}[t]
    \centering
    \includegraphics[width=\textwidth]{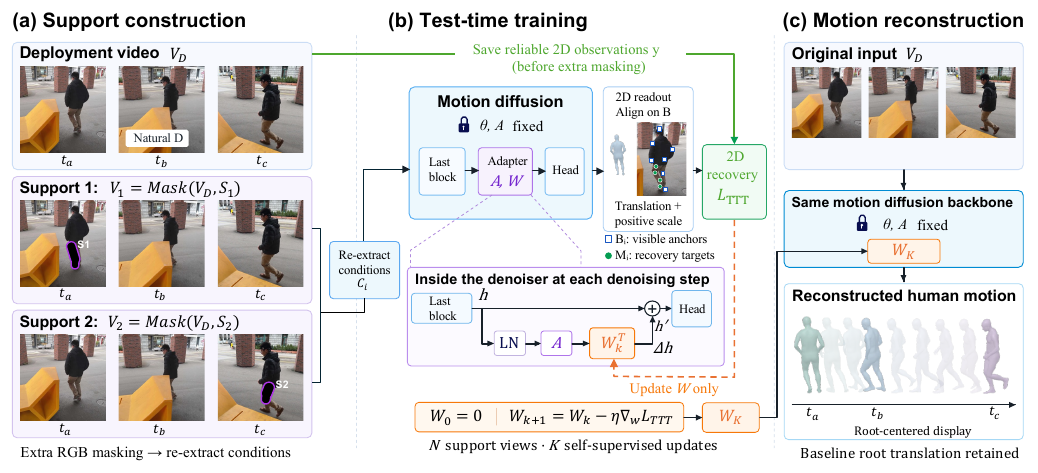}
    \caption{\textbf{Test-time training from video observations.}
    (a) We save reliable 2D observations, then apply extra RGB masks and re-extract conditions.
    (b,c) We update fast weights using $\mathcal L_{\mathrm{TTT}}$ (\cref{eq:online_objective}) with $\theta$ and $A$ fixed, then reconstruct the original input with its baseline root.
    Both support views retain the original natural occlusion.}
    \label{fig:test_time_ttt}
\end{figure*}

Given an occluded monocular RGB video $V_D=\{I_t^D\}_{t=1}^{T}$, we reconstruct the subject's complete three-dimensional motion using reliable observations from the same video in a setting that permits observations before and after an occlusion.
$D$ denotes missing visual evidence, which can arise naturally or be simulated with RGB masks. We use such masks on annotated training videos because naturally occluded videos with paired 3D motion are limited.
We keep the pretrained reconstruction system $\theta$ frozen while learning video-specific fast weights $W$ within its motion denoiser, using an update space defined by a shared basis $A$.
The basis can be learned from training videos with 3D annotations.
\Cref{fig:test_time_ttt} shows the test-time workflow.

\subsection{Video-Specific Support Construction}
\label{sec:support}

A frozen frontend $\Phi$ extracts conditioning $C_D$ and estimated two-dimensional body locations $y_{tp}$ with confidence $c_{tp}$, where $t$ and $p$ index frames and body correspondences, respectively.
From the reliable observations $\mathcal O$ retained by validity checks, we save targets and form $N$ recovery tasks for a limb that is unreliable elsewhere in the video:
\begin{equation}
    V_i=\operatorname{Mask}(V_D,S_i),\qquad C_i=\Phi(V_i).
    \label{eq:support_views}
\end{equation}
Each mask $S_i$ removes a body region over a contiguous window with reliable observations of that limb.
GENMO prioritizes the longest consecutive unreliable interval, whereas DuoMo ranks limbs by their mean missing-observation fraction.
With the original occlusion retained in $V_i$, we rerun the affected frontend computations on the masked RGB, including visual features and baseline proposals used to condition generation.

The observations newly erased by $S_i$ form recovery targets $\mathcal M_i=\{(t,p)\in\mathcal O:y_{tp}\in S_i(t)\}$, while a subset of the remaining reliable observations provides alignment anchors $\mathcal B_i\subseteq\mathcal O\setminus\mathcal M_i$.
GENMO further requires these anchors to remain reliable after support re-extraction.
Both sets retain the saved deployment estimates as their targets, so masking changes the generator's input without replacing the supervision with newly predicted locations.
These estimated observations, together with their reliability, determine support selection without hidden three-dimensional labels or ground-truth natural-occlusion segmentation.

\subsection{Test-Time Training of Motion Diffusion}
\label{sec:online_ttt}

\paragraph{Fast-weight update space.}
Within the diffusion Transformer~\cite{peebles2023dit}, we add a low-rank residual~\cite{hu2022lora} to the final block output $h$:
\begin{equation}
    h'=h+\bigl(\operatorname{LN}(h)A\bigr)W^\top,
    \qquad A,W\in\mathbb R^{d\times r}.
    \label{eq:fast_weights}
\end{equation}
Here, $d$ is the feature dimension and $r$ the update rank, and layer normalization has no trainable affine parameters.
Each backbone has its own basis shared across videos, while $W$ starts from zero for every video to recover the frozen prediction before any update.
We initialize $A$ by reduced QR of a Gaussian matrix and either retain it for Fixed-Basis TTT or learn it through meta-training without re-orthogonalization.

\paragraph{Geometric recovery.}
Let $F_{\theta,A,W}$ denote generation and geometric decoding with each input's frozen baseline root trajectory retained (\cref{eq:fixed_root_policy}).
For support $i$, we generate $\hat X_i(W)=F_{\theta,A,W}(C_i;\xi_i)$, keeping the sampling initialization $\xi_i$ fixed across updates.
Using the fixed camera, we project the predicted body and normalize both its projections and the saved observations $y_{tp}$ by frame width and height, obtaining $x_{tp}^{(i)}$ and $u_{tp}$, respectively.
To evaluate recovery on erased observations, we align predictions to the saved observations using the visible anchors, whose per-frame weights and centers are:
\begin{equation}
\begin{aligned}
    \omega_{tp}^{(i)}
    &=\frac{\mathbf 1[(t,p)\in\mathcal B_i]c_{tp}}
      {\max(\sum_{j:(t,j)\in\mathcal B_i}c_{tj},\delta)},\\
    \mu_{x,t}^{(i)}&=\sum_p\omega_{tp}^{(i)}x_{tp}^{(i)},\qquad
    \mu_{u,t}^{(i)}=\sum_p\omega_{tp}^{(i)}u_{tp},
\end{aligned}
    \label{eq:anchor_centers}
\end{equation}
where $\delta=10^{-8}$.
Writing $\tilde x_{tp}^{(i)}=x_{tp}^{(i)}-\mu_{x,t}^{(i)}$ and $\tilde u_{tp}^{(i)}=u_{tp}-\mu_{u,t}^{(i)}$, the fitted scale is
\begin{equation}
    s_t^{(i)}=\max\!\left(
    \frac{\sum_p\omega_{tp}^{(i)}\tilde x_{tp}^{(i)\top}\tilde u_{tp}^{(i)}}
         {\sum_p\omega_{tp}^{(i)}\|\tilde x_{tp}^{(i)}\|_2^2},
    10^{-6}\right).
    \label{eq:anchor_scale}
\end{equation}
Before the lower bound, this is the confidence-weighted least-squares scale.
We fit scale only with at least six anchors and weighted prediction variance above $\delta$, otherwise using $s_t^{(i)}=1$.
A target frame without valid anchors is rejected.
The recovery objective is
\begin{equation}
\begin{aligned}
    r_{tp}^{(i)}
    &=s_t^{(i)}\bigl(x_{tp}^{(i)}-\mu_{x,t}^{(i)}\bigr)
      -\bigl(u_{tp}-\mu_{u,t}^{(i)}\bigr),\\
    \mathcal L_{\mathrm{rec}}^{(i)}
    &=\frac{1}{|\mathcal M_i|}
      \sum_{(t,p)\in\mathcal M_i}\rho_\epsilon\bigl(r_{tp}^{(i)}\bigr),
\end{aligned}
    \label{eq:recovery_objective}
\end{equation}
where $\rho_\epsilon(r)=\sqrt{\|r\|_2^2+\epsilon^2}-\epsilon$ and $\epsilon=10^{-3}$ for normalized two-dimensional residuals.
Alignment uses anchor-centered coordinates and a positive isotropic scale without rotation, with differentiable predicted centers and fitted scale.
Confidence weights are used to fit the anchors, while recovery targets are averaged equally within each support.

To retain consistency with the remaining observations, the visible-anchor term uses unaligned projections:
\begin{equation}
    \mathcal L_{\mathrm{vis}}^{(i)}
    =\frac{1}{|\mathcal B_i|}
      \sum_{(t,p)\in\mathcal B_i}
      \rho_\epsilon\bigl(x_{tp}^{(i)}-u_{tp}\bigr).
    \label{eq:visible_objective}
\end{equation}
Both losses average over their own point--time target sets.

\noindent The support-averaged online objective is
\begin{equation}
    \mathcal L_{\mathrm{TTT}}
    =\frac{1}{N}\sum_{i=1}^{N}
    \left(\mathcal L_{\mathrm{rec}}^{(i)}
    +\lambda_{\mathrm{vis}}\mathcal L_{\mathrm{vis}}^{(i)}\right).
    \label{eq:online_objective}
\end{equation}
We use $\lambda_{\mathrm{vis}}=0$ for DuoMo and $\lambda_{\mathrm{vis}}=1$ for GENMO.
We take $K$ unclipped SGD updates with learning rate $\eta$:
\begin{equation}
    W_{k+1}=W_k-\eta\nabla_{W_k}\mathcal L_{\mathrm{TTT}}(A,W_k),
    \quad W_0=0.
    \label{eq:inner_update}
\end{equation}
Gradients pass through the full sampling sequence and projection to $W$, with pretrained parameters fixed.
After $K$ updates, we reconstruct the deployment input:
\begin{equation}
    \hat X_D=F_{\theta,A,W_K}(C_D;\xi_D).
    \label{eq:deployment_reconstruction}
\end{equation}
We use the fast weights $W_K$ after the fixed $K$ updates and retain the root trajectory predicted by the frozen backbone for the same input.
The visible term penalizes disagreement with the remaining observations, while the predicted body geometry can still change.

\subsection{Meta-Learning the Update Basis}
\label{sec:meta_basis}
\begingroup
\setlength{\abovedisplayskip}{4pt plus 1pt minus 1pt}
\setlength{\belowdisplayskip}{4pt plus 1pt minus 1pt}
\setlength{\abovedisplayshortskip}{0pt plus 1pt}
\setlength{\belowdisplayshortskip}{3pt plus 1pt minus 1pt}

During training, we learn $A$ from three-dimensional reconstruction of the deployment input after the two-dimensional support updates (\cref{fig:training_meta}).
Each episode pairs a deployment input and support tasks with three-dimensional labels for the same person and frames.
The inner loop follows \cref{eq:inner_update} using two-dimensional observations only, and the outer objective evaluates the original deployment input with the resulting $W_K(A)$:
\begin{equation}
    \min_A\;\mathbb E_{\mathcal E\sim\mathcal D_{\mathrm{train}}}
    \left[\mathcal L_{\mathrm{meta}}\bigl(\hat Q_D(A,W_K(A)),Q_D^*\bigr)\right].
    \label{eq:meta_objective}
\end{equation}
Here, $\hat Q_D$ and $Q_D^*$ are root-centered surface sequences represented by 595 points, with the respective predicted and labeled roots subtracted without rotation or similarity alignment.
DuoMo generates these surface points directly, while GENMO uses a fixed mapping from its decoded body mesh.
Let $\mathcal V_{\mathrm{GT}}$ denote valid labeled point--time indices, with $\mathcal H$ comprising those projecting inside the controlled deployment mask.
The training complement $\mathcal C=\mathcal V_{\mathrm{GT}}\setminus\mathcal H$ is distinct from online anchors and physical visibility.
With $e_{tp}=\hat Q_{D,tp}-Q_{D,tp}^*$, the outer losses are
\begin{equation}
\begin{aligned}
    E_R&=\frac{1}{|R|}\sum_{(t,p)\in R}\|e_{tp}\|_2,\\
    \mathcal L_{\mathrm{meta}}^{\mathrm{DuoMo}}
       &=\frac{1}{|\mathcal H|}\sum_{(t,p)\in\mathcal H}\rho_{10^{-3}}(e_{tp}),\\
    \mathcal L_{\mathrm{meta}}^{\mathrm{GENMO}}
       &=\tfrac12 E_{\mathcal H}+\tfrac12 E_{\mathcal C}.
\end{aligned}
    \label{eq:outer_region_losses}
\end{equation}
Here, $R\in\{\mathcal H,\mathcal C\}$, and three-dimensional residuals are measured in meters.
GENMO assigns equal coefficients to the two regional means regardless of point counts, balancing hidden recovery and reconstruction elsewhere while allowing individual point errors to change.

\paragraph{Differentiating through self-supervised updates.}
The basis influences the final prediction both directly and through the fast weights learned by the inner loop.
Let $a=\operatorname{vec}(A)$, $w_k=\operatorname{vec}(W_k)$, and $J_k=\partial w_k/\partial a$.
The outer gradient is
\begin{equation}
    \frac{d\mathcal L_{\mathrm{meta}}}{da}
    =\frac{\partial\mathcal L_{\mathrm{meta}}}{\partial a}
     +J_K^\top\frac{\partial\mathcal L_{\mathrm{meta}}}{\partial w_K},
    \label{eq:meta_total_gradient}
\end{equation}
where each partial derivative holds the other argument fixed.
The first term captures the basis's direct effect on reconstruction, while the second captures how the basis changes the self-supervised updates and therefore the adapted prediction.
Define $g_k=\nabla_{w_k}\mathcal L_{\mathrm{TTT}}(a,w_k)$.
Its derivatives with respect to $w_k$ and $a$ are denoted by $H_{ww,k}$ and $H_{wa,k}$, respectively.
Differentiating \cref{eq:inner_update} gives
\begin{equation}
    J_{k+1}=J_k-\eta\left(H_{ww,k}J_k+H_{wa,k}\right),
    \quad J_0=0.
    \label{eq:meta_sensitivity}
\end{equation}
The mixed derivative $H_{wa,k}$ captures how the basis changes the self-supervised gradient, allowing the training objective to evaluate the resulting update through its effect on three-dimensional reconstruction.
We evaluate the required derivative products without explicitly constructing the matrices in \cref{eq:meta_sensitivity}.
DuoMo retains the unrolled inner graph, while GENMO recomputes support losses in reverse order to differentiate the same sequence of SGD updates.

DuoMo's sampling graph uses the following differentiation rules, which preserve the norm values and first-order guidance gradients.
We retain native stop-gradient operations on the pose and root terms in reprojection guidance, treating them as constants while differentiating the remaining operations.
The acceleration norm is nondifferentiable at zero, where we use the zero subgradient and set subsequent derivatives to zero.
For positive norms below $10^{-6}\,\mathrm{m/s^2}$, we treat the normalization denominator as constant when computing higher-order derivatives.

The inner loop updates $W$ with $A$ fixed, while the outer loss differentiates through $W_K(A)$.
Adam~\cite{kingma2015adam} updates only $A$ using \cref{eq:meta_total_gradient}, with the backbone frozen.
At test time, $A$ remains fixed and $W$ is reset for each video, with no three-dimensional labels available.

\begin{figure}[t]
    \centering
    \includegraphics[width=\linewidth]{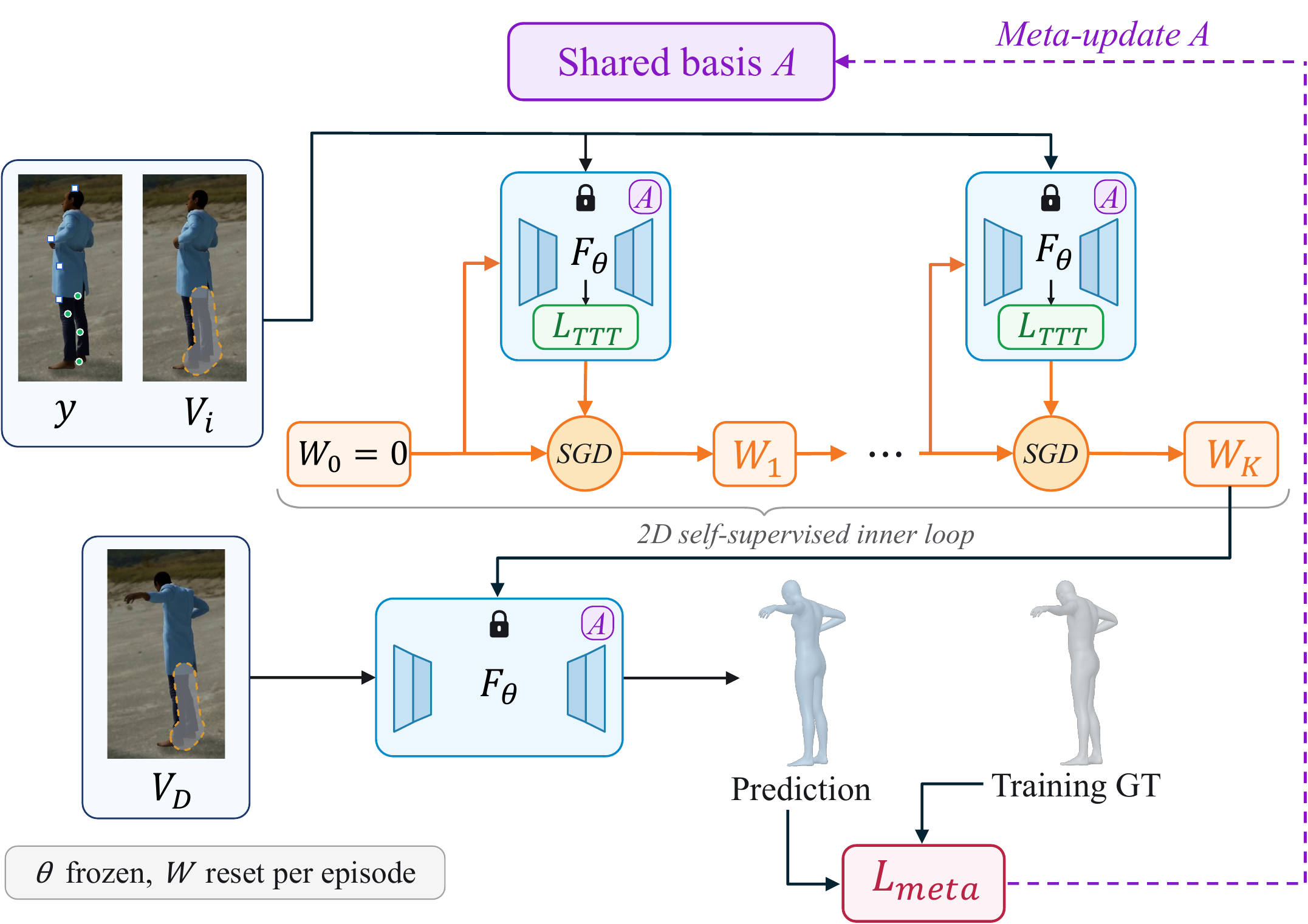}
    \caption{\textbf{Meta-training the shared update basis.}
    All $F_\theta$ blocks share the frozen backbone and basis $A$, with support conditions from $V_i$ and recovery targets and anchors from saved observations $y$.
    Starting from $W_0=0$, support updates yield $W_K(A)$ for deployment reconstruction, and the paired 3D objective $\mathcal L_{\mathrm{meta}}$ in \cref{eq:outer_region_losses} updates $A$ through both reconstruction and the inner steps.
    Translucent masks are for display, while masked RGB pixels are erased in model inputs.}
    \label{fig:training_meta}
\end{figure}

\paragraph{Backbone instantiations.}
We add fast weights to DuoMo's world-space denoiser~\cite{wang2026duomo} and GENMO's motion denoiser~\cite{li2025genmo}, retaining their pretrained networks and samplers (DDIM~\cite{song2021ddim} for GENMO).
We extract conditions from original or additionally masked RGB and evaluate DuoMo's final world-stage output and GENMO's output lifted with known cameras (\cref{sec:experimental_setup}).
Recovery uses 595 body correspondences for DuoMo and COCO17 joints for GENMO.
For decoded points $P$, root preservation gives
\begin{equation}
    X_{tp}^{\mathrm{fixed}}=P_{tp}-r_t(P)+r_t^0,
    \label{eq:fixed_root_policy}
\end{equation}
where $r_t(P)$ is the decoded root and $r_t^0$ is the frozen baseline root for the same input.
Each support uses its own frozen root trajectory, while final reconstruction uses the deployment input's frozen root.
\endgroup

\begingroup
\setlength{\parskip}{0pt}
\makeatletter\renewcommand\paragraph{\@startsection{paragraph}{4}{\z@}{6pt}{-1em}{\normalfont\normalsize\bfseries}}\makeatother
\setlength{\textfloatsep}{8pt plus 1pt minus 1pt}
\setlength{\dbltextfloatsep}{10pt plus 1pt minus 1pt}
\edef\experimenttopnumber{\arabic{topnumber}}
\edef\experimentdbltopnumber{\arabic{dbltopnumber}}
\setcounter{topnumber}{1}
\setcounter{dbltopnumber}{1}
\section{Experiments}
\label{sec:experiments}

\subsection{Experimental Setup}
\label{sec:experimental_setup}

\paragraph{Data and protocols.}
We evaluate controlled RGB occlusions on BEDLAM~\cite{black2023bedlam}, with 224 conditions from 31 development source groups and 84 conditions from seven held-out groups.
We select the held-out groups before reconstruction and exclude them from TTT training and method selection, though overlap with backbone pretraining remains unverified.
On EMDB-1~\cite{kaufmann2023emdb}, we reconstruct motion from the original RGB, masking only the TTT support views.
Our custom known-camera protocol differs from the official full-sequence benchmark: we reset fast weights per window of at most 120 frames and report whole-body scores on the 204 of 210 windows evaluable by all methods, without a natural-occlusion partition.

\begin{table}[!t]
    \centering
    \small
    \setlength{\tabcolsep}{2.5pt}
    \renewcommand{\arraystretch}{1.03}
    \sisetup{mode=text, reset-text-series=false, table-number-alignment=center}
    \begin{tabular}{@{}ll*{3}{S[table-format=2.3]}S[table-format=2.1]@{}}
        \toprule
        \multirow{2}{*}{Backbone} & \multirow{2}{*}{Method}
        & \multicolumn{3}{c}{PVE (mm) $\downarrow$}
        & \multicolumn{1}{c}{\multirow{2}{*}{\shortstack{Win rate\\(\%) $\uparrow$}}} \\
        \cmidrule(lr){3-5}
        & & {H} & {Clear} & {All} & \\
        \midrule
        \multicolumn{6}{@{}l}{\textit{(a) BEDLAM development set}} \\
        \addlinespace[1pt]
        \multirow{3}{*}{\textbf{DuoMo}}
        & Frozen & 75.270 & 55.162 & 56.688 & {---} \\
        & Fixed-Basis & 73.368 & 54.278 & 55.764 & \bfseries 83.9 \\
        & Meta + TTT & \bfseries 72.852 & \bfseries 54.153 & \bfseries 55.624 & \bfseries 83.9 \\
        \midrule
        \multirow{3}{*}{\textbf{GENMO}}
        & Frozen & 76.109 & 43.870 & 47.304 & {---} \\
        & Fixed-Basis & \bfseries 73.813 & 44.036 & 47.394 & \bfseries 67.7 \\
        & Meta + TTT & 73.828 & \bfseries 43.646 & \bfseries 47.026 & \bfseries 67.7 \\
        \midrule
        \multicolumn{6}{@{}l}{\textit{(b) Held-out source groups}} \\
        \addlinespace[1pt]
        \multirow{3}{*}{\textbf{DuoMo}}
        & Frozen & 84.258 & 51.058 & 52.414 & {---} \\
        & Fixed-Basis & 84.194 & 50.991 & 52.347 & \bfseries 85.7 \\
        & Meta + TTT & \bfseries 84.130 & \bfseries 50.961 & \bfseries 52.317 & 71.4 \\
        \midrule
        \multirow{3}{*}{\textbf{GENMO}}
        & Frozen & 98.135 & \bfseries 62.792 & 64.079 & {---} \\
        & Fixed-Basis & \bfseries 96.846 & 62.895 & 64.140 & 71.4 \\
        & Meta + TTT & 97.264 & \bfseries 62.792 & \bfseries 64.055 & \bfseries 85.7 \\
        \bottomrule
    \end{tabular}
    \caption{\textbf{Controlled-occlusion reconstruction on BEDLAM.}
    Errors are root-centered full-mesh PVE.
    Win rates report the percentage of source groups with lower mean Hidden PVE than Frozen.}
    \label{tab:controlled}

\end{table}
\begin{table}[!t]
    \centering
    \small
    \setlength{\tabcolsep}{1.5pt}
    \renewcommand{\arraystretch}{1.03}
    \sisetup{mode=text, reset-text-series=false, table-number-alignment=center}
    \begin{tabular*}{\columnwidth}{@{\extracolsep{\fill}}ll
        S[table-format=3.3]S[table-format=2.3]S[table-format=3.3]S[table-format=3.3]@{}}
        \toprule
        \multirow{2}{*}{Backbone} & \multirow{2}{*}{Method}
        & {MPJPE} & {PA-MPJPE} & {MVE} & {Accel.} \\
        & & {(mm) $\downarrow$} & {(mm) $\downarrow$} & {(mm) $\downarrow$} & {(m/s$^2$) $\downarrow$} \\
        \midrule
        \multicolumn{2}{@{}l}{WHAM~\cite{shin2024wham}} & 81.284 & 54.808 & 97.626 & 16.633 \\
        \multicolumn{2}{@{}l}{GVHMR~\cite{gvhmr2024}} & 76.828 & 44.523 & 87.575 & 10.062 \\
        \multicolumn{2}{@{}l}{CycleAdapt~\cite{nam2023cycleadapt}} & 117.477 & 82.404 & 137.158 & 28.567 \\
        \multicolumn{2}{@{}l}{PromptHMR~\cite{wang2025prompthmr}} & 73.016 & 42.680 & 84.815 & 19.578 \\
        \multicolumn{2}{@{}l}{CameraHMR~\cite{patel2025camerahmr}} & 77.160 & 47.637 & 91.516 & 155.440 \\
        \midrule
        \multirow{3}{*}{\textbf{DuoMo}}
        & Frozen & 84.348 & 56.986 & 97.480 & \bfseries 5.787 \\
        & Fixed-Basis & 84.181 & 56.784 & 97.268 & 5.789 \\
        & Meta + TTT & \bfseries 84.098 & \bfseries 56.720 & \bfseries 97.190 & 5.795 \\
        \midrule
        \multirow{3}{*}{\textbf{GENMO}}
        & Frozen & 79.523 & 45.753 & 90.325 & 11.373 \\
        & Fixed-Basis & \bfseries 76.062 & 45.648 & \bfseries 86.993 & \bfseries 11.365 \\
        & Meta + TTT & 76.828 & \bfseries 45.620 & 87.703 & 11.368 \\
        \bottomrule
    \end{tabular*}
    \caption{\textbf{Pose reconstruction accuracy and acceleration on EMDB-1.}
    Results follow our custom known-camera, windowed protocol.
    Accel. denotes world-space acceleration error.}
    \label{tab:real_video}

    \par\vspace{\floatsep}
    \centering
    \small
    \setlength{\tabcolsep}{1.4pt}
    \renewcommand{\arraystretch}{1.03}
    \sisetup{mode=text, reset-text-series=false, table-number-alignment=center}
    \begin{tabular*}{\columnwidth}{@{\extracolsep{\fill}}ll
        S[table-format=3.3]S[table-format=3.3]S[table-format=2.3]S[table-format=1.3]@{}}
        \toprule
        \multirow{2}{*}{Backbone} & \multirow{2}{*}{Method}
        & \multicolumn{2}{c}{MPJPE$_{100}$ (mm) $\downarrow$}
        & {Jitter $\downarrow$} & {\shortstack{Foot\\sliding $\downarrow$}} \\
        \cmidrule(lr){3-4}
        & & {WA} & {W} & {($10$ m/s$^3$)} & {(mm/frame)} \\
        \midrule
        \multirow{3}{*}{\textbf{DuoMo}}
        & Frozen & 103.710 & 233.396 & \bfseries 12.232 & \bfseries 5.812 \\
        & Fixed-Basis & 103.541 & 233.269 & 12.263 & 5.822 \\
        & Meta + TTT & \bfseries 103.480 & \bfseries 232.872 & 12.300 & 5.830 \\
        \midrule
        \multirow{3}{*}{\textbf{GENMO}}
        & Frozen & 67.494 & 123.410 & 53.583 & \bfseries 9.606 \\
        & Fixed-Basis & \bfseries 66.793 & \bfseries 120.752 & \bfseries 53.545 & 9.612 \\
        & Meta + TTT & 66.928 & 121.382 & 53.560 & 9.617 \\
        \bottomrule
    \end{tabular*}
    \caption{\textbf{World-space accuracy and motion quality on EMDB-1.}
    WA and W denote WA-MPJPE$_{100}$ and W-MPJPE$_{100}$, aligned using all window frames and the first two frames, respectively.}
    \label{tab:real_motion}

\end{table}

We score DuoMo's final two-stage mesh after re-extracting RGB conditions, while published local scores use the camera stage with precomputed conditions~\cite{wang2026duomo}.

\paragraph{Comparisons.}
Frozen keeps $W=0$, while Fixed-Basis TTT and Meta + TTT use the initial and learned bases, respectively.
In the main comparison, all three variants of a given backbone share camera inputs, the frozen root trajectory, and 50-step sampling. The two TTT variants share $N=2$ supports and online settings and use the output after $K=3$ updates, with no test 3D labels for \mbox{support} construction, updates, or output selection.
We average scores from three final Meta checkpoints and match their 1,024-update budget in the training controls.
We score external methods with the same EMDB evaluator while retaining their own preprocessing and camera settings. These rows compare complete systems, while the Frozen-to-Fixed and Fixed-to-Meta comparisons distinguish the effects of test-time updates and basis learning.

\begin{figure*}[t]
    \centering
    \includegraphics[width=\textwidth]{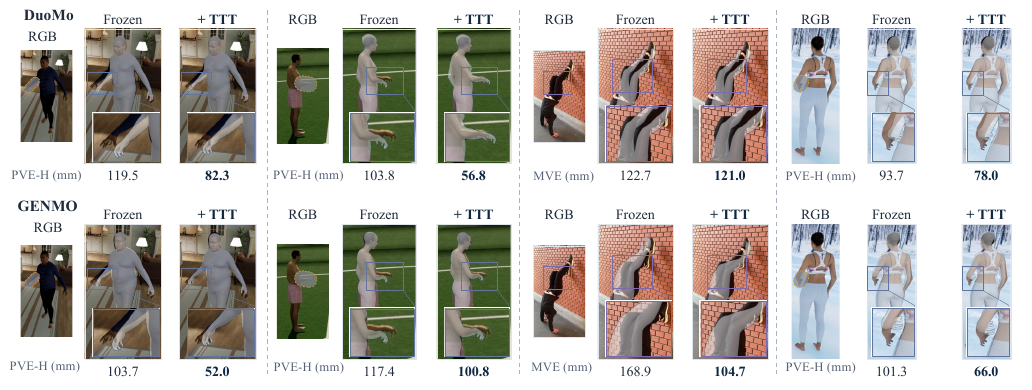}
    \caption{\textbf{Local pose correction with DuoMo (top) and GENMO (bottom).}
    Selected frames compare Frozen and Meta + TTT using per-frame Hidden PVE on BEDLAM and whole-body MVE on EMDB (mm).
    Gray masks mark synthetic BEDLAM occlusions (RGB restored for display), while the EMDB example shows natural self-occlusion.}
    \label{fig:qualitative_main}
\end{figure*}
\begin{table}[t]
    \centering
    \small
    \setlength{\tabcolsep}{1.5pt}
    \renewcommand{\arraystretch}{1.03}
    \sisetup{mode=text, reset-text-series=false, table-number-alignment=center}
    \begin{tabular*}{\linewidth}{@{\extracolsep{\fill}}ll
        *{3}{S[table-format=-1.3]}S[table-format=2.1]@{}}
        \toprule
        \multirow{2}{*}{Backbone} & \multirow{2}{*}{Variant}
        & \multicolumn{3}{c}{$\Delta$PVE (mm) $\uparrow$}
        & {\multirow{2}{*}{\shortstack{Deg.\\(\%) $\downarrow$}}} \\
        \cmidrule(lr){3-5}
        & & {H} & {Clear} & {All} & \\
        \midrule
        \multirow{4}{*}{\textbf{DuoMo}}
        & Default & 0.000 & 0.000 & 0.000 & \bfseries 1.0 \\
        & Direct 2D & -1.022 & -0.732 & -0.749 & 6.7 \\
        & Translation only & -0.197 & -0.422 & -0.416 & 3.4 \\
        & Cross-video & -2.015 & -0.908 & -0.953 & 1.3 \\
        \midrule
        \multirow{5}{*}{\textbf{GENMO}}
        & Default & 0.000 & 0.000 & 0.000 & 16.1 \\
        & Direct 2D & \bfseries 0.083 & 0.232 & 0.223 & 21.2 \\
        & Translation only & -0.024 & \bfseries 0.332 & \bfseries 0.315 & 21.2 \\
        & w/o visible term & -1.435 & -0.556 & -0.583 & 16.8 \\
        & Cross-video & -1.709 & 0.017 & -0.024 & \bfseries 6.5 \\
        \bottomrule
    \end{tabular*}
    \caption{\textbf{Self-supervision and support construction.}
    Default uses translation-and-scale alignment and same-video supports, with the visible-anchor term disabled for DuoMo and enabled for GENMO.
    Gains are relative to Default, while degradation is measured against Frozen.}
    \label{tab:support_ablation}

\end{table}
\begin{table}[t]
    \centering
    \small
    \setlength{\tabcolsep}{1.5pt}
    \renewcommand{\arraystretch}{1.03}
    \sisetup{mode=text, reset-text-series=false, table-number-alignment=center}
    \begin{tabular*}{\linewidth}{@{\extracolsep{\fill}}ll
        *{3}{S[table-format=-1.3]}S[table-format=2.1]@{}}
        \toprule
        \multirow{2}{*}{Backbone} & \multirow{2}{*}{Variant}
        & \multicolumn{3}{c}{$\Delta$PVE (mm) $\uparrow$}
        & {\multirow{2}{*}{\shortstack{Deg.\\(\%) $\downarrow$}}} \\
        \cmidrule(lr){3-5}
        & & {H} & {Clear} & {All} & \\
        \midrule
        \multirow{2}{*}{\textbf{(a) DuoMo}}
        & Fixed-Basis & 0.000 & 0.000 & 0.000 & \bfseries 1.0 \\
        & Meta (Hidden) & \bfseries 0.517 & \bfseries 0.125 & \bfseries 0.140 & 2.0 \\
        \midrule
        \multirow{3}{*}{\textbf{(b) GENMO}}
        & Fixed-Basis & 0.000 & 0.000 & 0.000 & 16.8 \\
        & Meta (Hidden) & -0.339 & 0.095 & 0.074 & 10.7 \\
        & Meta (Balanced) & \bfseries 0.229 & \bfseries 0.434 & \bfseries 0.425 & \bfseries 9.2 \\
        \midrule
        \multirow{3}{*}{\textbf{(c) GENMO}}
        & Fixed-Basis & 0.000 & 0.000 & 0.000 & 16.1 \\
        & Meta (Hidden) & -0.323 & 0.136 & 0.109 & \bfseries 12.6 \\
        & Meta (Balanced) & -0.015 & \bfseries 0.390 & \bfseries 0.368 & 12.8 \\
        \bottomrule
    \end{tabular*}
    \caption{\textbf{Meta-learning the update basis.}
    Each block uses its Fixed-Basis reference, with the visible-anchor term disabled in (a,b) and enabled in (c).
    Degradation is relative to Frozen.}
    \label{tab:meta_ablation}

\end{table}
\paragraph{Metrics.}
On BEDLAM, we report root-centered full-mesh SMPL-X~\cite{pavlakos2019smplx} PVE with equal weight per source group.
Hidden ($H$) and Clear cover valid ground-truth projections inside and outside the deployment mask, respectively. Clear can include physical occlusions, and All also includes valid out-of-frame vertices.

On EMDB, we use common SMPL~\cite{loper2015smpl} geometry and 24 joints, reporting frame-weighted errors on shared valid samples for each metric. Local errors are root-centered, with an additional per-frame similarity fit for PA-MPJPE, while Accel.\ uses world coordinates without per-frame centering to retain the effect of root translation.

Positive $\Delta E=E_{\mathrm{reference}}-E_{\mathrm{candidate}}$ indicates improvement, and Deg.\ is the source-weighted rate of Hidden PVE increases exceeding 5\,mm relative to Frozen.
If support construction fails or adaptation yields an invalid prediction, we score the same-input Frozen output when valid. The supplement gives the evaluation settings, paired confidence intervals, and coverage counts that distinguish scored Frozen fallbacks from cases without a valid prediction.

\subsection{Reconstruction Results}
\label{sec:quantitative_results}

\paragraph{Controlled occlusion.}
On the BEDLAM development set, Fixed-Basis TTT lowers mean Hidden PVE relative to Frozen by 1.901\,mm for DuoMo and 2.297\,mm for GENMO, showing that test-time updates can improve reconstruction in masked regions without a learned basis (\cref{tab:controlled}).
Gains are smaller on held-out sources, where Meta lowers Hidden PVE relative to Frozen by 0.127\,mm for DuoMo and 0.871\,mm for GENMO. For GENMO, Fixed yields the larger mean gain, but Meta improves over Frozen in more groups (85.7\% versus 71.4\%).

\paragraph{Real-video reconstruction.}
Both TTT variants lower MPJPE, PA-MPJPE, and MVE relative to their matched Frozen baselines, while PromptHMR achieves the lowest values on these three metrics (\cref{tab:real_video}).
Relative to Frozen, Meta lowers whole-body MVE by 0.290\,mm for DuoMo and 2.622\,mm for GENMO. For GENMO, Fixed has 0.710\,mm lower MVE than Meta, a difference also supported by the subject-paired analysis in the supplement.
World-space position errors also decline with the root trajectory fixed (\cref{tab:real_motion}), although acceleration error and jitter rise slightly for DuoMo and fall slightly for GENMO, and foot sliding increases for both.
Pose updates can shift the feet even when the root is fixed, and the mixed results are consistent with position losses that do not explicitly constrain temporal derivatives or foot contact.

\paragraph{Qualitative comparison.}
\label{sec:qualitative_results}
\Cref{fig:qualitative_main} shows forearm, wrist, and hand adjustments on BEDLAM, including grass-scene examples where Hidden PVE falls while Clear PVE rises.
In the displayed EMDB handstand frame, GENMO shows a larger shift in the overlapping legs than DuoMo, alongside a reduction in whole-body MVE.

\begin{figure*}[t]
    \centering
    \includegraphics[width=\textwidth]{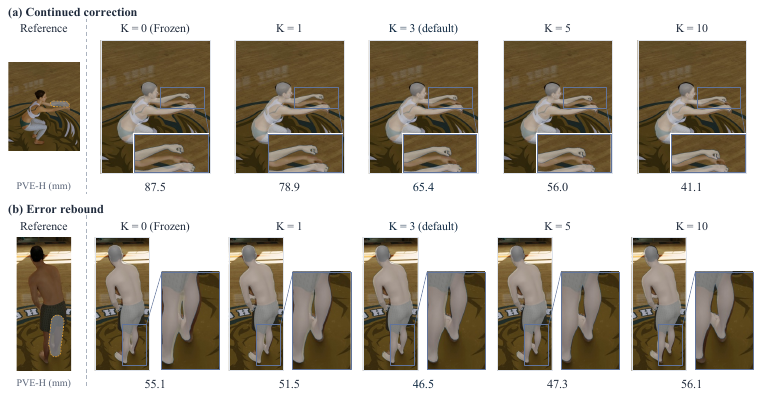}
    \caption{\textbf{Effect of test-time update count.}
    Each row holds one frame fixed along a GENMO trajectory at $K=0,1,3,5,10$, showing continued forearm correction (a) and leg-error rebound (b), with single-frame Hidden PVE in mm.
    Gray regions mark artificial input masks, with original RGB restored only for display.}
    \label{fig:qualitative_updates}
\end{figure*}
\begin{figure}[!t]
    \centering
    \includegraphics[width=\columnwidth]{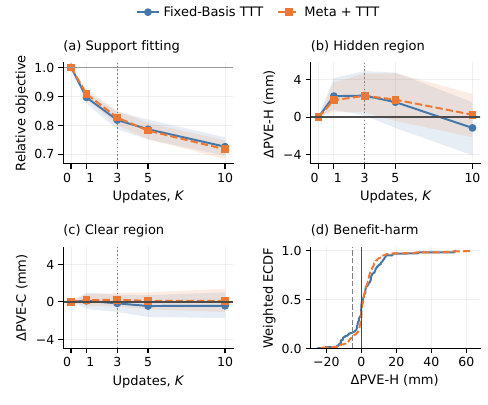}
    \caption{\textbf{GENMO update dynamics.}
    (a) Support objective normalized by its initial value, (b,c) Hidden/Clear PVE gains, and (d) source-weighted ECDFs at $K=3$.
    Bands show 95\% source-bootstrap intervals, and dotted lines mark $K=3$.}
    \label{fig:update_dynamics}
\end{figure}

\subsection{Ablation Studies}
\label{sec:ablations}

\paragraph{Self-supervision and support.}
With the basis fixed, same-video supports yield lower Hidden PVE than cross-video supports by 2.015\,mm for DuoMo and 1.709\,mm for GENMO (\cref{tab:support_ablation}).
Both variants reconstruct the same video, with the donor matching procedure given in the supplement.
GENMO's cross-video supports nevertheless produce fewer large degradations, illustrating why the mean and the degradation rate can favor different variants.
Compared with direct 2D recovery, alignment also reduces large degradations on both backbones, although GENMO's mean Hidden PVE rises slightly.
Removing GENMO's visible-anchor loss raises Hidden PVE by 1.435\,mm and increases PVE outside the mask as well as over the full mesh.

\paragraph{Learning the update basis.}
Relative to the matched fixed bases, DuoMo's learned basis lowers Hidden PVE by 0.517\,mm, while GENMO's default Meta variant lowers Clear and All PVE by 0.390 and 0.368\,mm, respectively, with nearly unchanged Hidden PVE (\cref{tab:meta_ablation}).
For GENMO, Balanced lowers mean Hidden PVE over Hidden by 0.568\,mm without the anchor loss and 0.308\,mm with it, though the latter paired interval includes zero.
Within each block, only the outer objective varies. Across blocks, the anchor loss changes both update objectives and the basis, while \cref{tab:support_ablation} isolates its test-time effect.

\clubpenalty=10000
\paragraph{Update dynamics and qualitative analysis.}
With GENMO's inputs and supports held fixed, Meta reduces the rate of Hidden PVE increases over 5\,mm from 16.1\% to 12.8\% at $K=3$, the inner-loop length used in meta-training, with nearly the same mean gain as Fixed (\cref{fig:update_dynamics}).
The support loss keeps falling beyond three updates, but Hidden gains diminish. At $K=10$, Fixed has higher mean Hidden PVE than Frozen and Meta's gain interval includes zero.
\Cref{fig:qualitative_updates} illustrates how these trajectories differ: the forearm continues to improve, while the leg example's single-frame Hidden PVE rises from 46.5 to 56.1\,mm between $K=3$ and $K=10$ despite better support fitting. Clear PVE also rises across the sequence, so support loss alone cannot determine when to stop.
\par
\setcounter{topnumber}{\experimenttopnumber}
\setcounter{dbltopnumber}{\experimentdbltopnumber}
\endgroup

\begingroup
\makeatletter
\def\cvprsection{\@startsection{section}{1}{\z@}{-6pt}{7pt}{\large\bf}}
\makeatother
\section{Conclusion}
\label{sec:conclusion}

We present test-time self-supervision for reconstructing human motion from occluded monocular videos.
Masking regions with reliable observations creates recovery tasks for updating fast weights in a pretrained motion diffusion model, which then reconstructs the original video.
Experiments with DuoMo and GENMO show that these updates improve pose accuracy under controlled occlusion and in windows from real videos, even with a fixed basis.
The additional benefit of learning a shared update basis varies across backbones and body regions.

\par\endgroup

\pagebreak

{
    \small
    \bibliographystyle{ieeenat_fullname}
    \bibliography{main}

@inproceedings{dalal2025oneminute,
  author = {Karan Dalal and Daniel Koceja and Jiarui Xu and Yue Zhao and Shihao Han and Ka Chun Cheung and Jan Kautz and Yejin Choi and Yu Sun and Xiaolong Wang},
  title = {{One-Minute Video Generation with Test-Time Training}},
  booktitle = {Proceedings of the IEEE/CVF Conference on Computer Vision and Pattern Recognition},
  pages = {17702--17711},
  year = {2025},
  url = {https://openaccess.thecvf.com/content/CVPR2025/html/Dalal_One-Minute_Video_Generation_with_Test-Time_Training_CVPR_2025_paper.html}
}

@inproceedings{feng2026inplacettt,
  author = {Guhao Feng and Shengjie Luo and Kai Hua and Ge Zhang and Wenhao Huang and Di He and Tianle Cai},
  title = {{In-Place Test-Time Training}},
  booktitle = {International Conference on Learning Representations},
  year = {2026},
  url = {https://proceedings.iclr.cc/paper_files/paper/2026/hash/ba6f5879d7f382241316f7dda7e6b8ac-Abstract-Conference.html},
  pages = {114452--114472},
  volume = {2026},
}

@inproceedings{finn2017maml,
      title={{Model-Agnostic Meta-Learning for Fast Adaptation of Deep Networks}},
      author={Chelsea Finn and Pieter Abbeel and Sergey Levine},
      year={2017},
      url={https://proceedings.mlr.press/v70/finn17a.html},
      booktitle={Proceedings of the 34th International Conference on Machine Learning},
      pages={1126--1135},
      volume={70},
      series={Proceedings of Machine Learning Research},
}

@inproceedings{gandelsman2022tttmae,
      title={{Test-Time Training with Masked Autoencoders}},
      author={Yossi Gandelsman and Yu Sun and Xinlei Chen and Alexei A. Efros},
      year={2022},
      url={https://proceedings.neurips.cc/paper_files/paper/2022/hash/bcdec1c2d60f94a93b6e36f937aa0530-Abstract-Conference.html},
      booktitle={Advances in Neural Information Processing Systems},
      volume={35},
      pages={29374--29385},
}

@inproceedings{guan2021boa,
  author={Shanyan Guan and Jingwei Xu and Yunbo Wang and Bingbing Ni and Xiaokang Yang},
  title={{Bilevel Online Adaptation for Out-of-Domain Human Mesh Reconstruction}},
  booktitle={Proceedings of the IEEE/CVF Conference on Computer Vision and Pattern Recognition},
  pages={10472--10481},
  year={2021},
  url={https://openaccess.thecvf.com/content/CVPR2021/html/Guan_Bilevel_Online_Adaptation_for_Out-of-Domain_Human_Mesh_Reconstruction_CVPR_2021_paper.html}
}

@article{guan2023dynaboa,
  author = {Shanyan Guan and Jingwei Xu and Michelle Zhang He and Yunbo Wang and Bingbing Ni and Xiaokang Yang},
  title = {{Out-of-Domain Human Mesh Reconstruction via Dynamic Bilevel Online Adaptation}},
  journal = {IEEE Transactions on Pattern Analysis and Machine Intelligence},
  volume = {45},
  number = {4},
  pages = {5070--5086},
  year = {2023},
  doi = {10.1109/TPAMI.2022.3194167}
}

@inproceedings{gvhmr2024,
      title={{World-Grounded Human Motion Recovery via Gravity-View Coordinates}},
      author={Zehong Shen and Huaijin Pi and Yan Xia and Zhi Cen and Sida Peng and Zechen Hu and Hujun Bao and Ruizhen Hu and Xiaowei Zhou},
      year={2024},
      doi={10.1145/3680528.3687565},
      url={https://arxiv.org/abs/2409.06662},
      booktitle={Proceedings of the SIGGRAPH Asia 2024 Conference Papers},
      pages={1--11},
      articleno={144},
}

@inproceedings{huang2026freqmotion,
  author = {Buzhen Huang and Chongyang Xu and Wentao Tang and Yuan Shu and Jingyi Ju and Binghui Zuo and Yangang Wang},
  title = {{Occluded Human Body Capture with Frequency Domain Denoising Prior}},
  booktitle = {Proceedings of the IEEE/CVF Conference on Computer Vision and Pattern Recognition},
  year = {2026},
  pages = {13930--13939},
  url = {https://openaccess.thecvf.com/content/CVPR2026/html/Huang_Occluded_Human_Body_Capture_with_Frequency_Domain_Denoising_Prior_CVPR_2026_paper.html}
}

@inproceedings{karunratanakul2024dno,
      title={{Optimizing Diffusion Noise Can Serve As Universal Motion Priors}},
      author={Korrawe Karunratanakul and Konpat Preechakul and Emre Aksan and Thabo Beeler and Supasorn Suwajanakorn and Siyu Tang},
      year={2024},
      url={https://arxiv.org/abs/2312.11994},
      booktitle={Proceedings of the IEEE/CVF Conference on Computer Vision and Pattern Recognition},
      pages={1334--1345},
}

@inproceedings{lal2025stride,
      title={{STRIDE: Single-Video Based Temporally Continuous Occlusion-Robust 3D Pose Estimation}},
      author={Rohit Lal and Saketh Bachu and Yash Garg and Arindam Dutta and Calvin-Khang Ta and Hannah D. Cruz and Dripta S. Raychaudhuri and M. Salman Asif and Amit K. Roy-Chowdhury},
      year={2025},
      url={https://arxiv.org/abs/2312.16221},
      booktitle={Proceedings of the IEEE/CVF Winter Conference on Applications of Computer Vision},
      pages={794--803},
      doi={10.1109/WACV61041.2025.00087},
}

@inproceedings{li2025genmo,
      title={{GENMO: A GENeralist Model for Human MOtion}},
      author={Jiefeng Li and Jinkun Cao and Haotian Zhang and Davis Rempe and Jan Kautz and Umar Iqbal and Ye Yuan},
      year={2025},
      url={https://arxiv.org/abs/2505.01425},
      booktitle={Proceedings of the IEEE/CVF International Conference on Computer Vision},
      pages={11766--11776},
}

@inproceedings{liu2021tttpp,
  author={Yuejiang Liu and Parth Kothari and Bastien {van Delft} and Baptiste Bellot-Gurlet and Taylor Mordan and Alexandre Alahi},
  title={{{TTT++}: When Does Self-Supervised Test-Time Training Fail or Thrive?}},
  booktitle={Advances in Neural Information Processing Systems},
  volume={34},
  year={2021},
  url={https://papers.nips.cc/paper/2021/hash/b618c3210e934362ac261db280128c22-Abstract.html},
  pages={21808--21820},
}

@inproceedings{nam2023cycleadapt,
  author={Hyeongjin Nam and Daniel Sungho Jung and Yeonguk Oh and Kyoung Mu Lee},
  title={{Cyclic Test-Time Adaptation on Monocular Video for 3D Human Mesh Reconstruction}},
  booktitle={Proceedings of the IEEE/CVF International Conference on Computer Vision},
  year={2023},
  url={https://openaccess.thecvf.com/content/ICCV2023/html/Nam_Cyclic_Test-Time_Adaptation_on_Monocular_Video_for_3D_Human_Mesh_ICCV_2023_paper.html},
  pages={14829--14839},
}

@inproceedings{nie2024metahmr,
      title={{Incorporating Test-Time Optimization into Training with Dual Networks for Human Mesh Recovery}},
      author={Yongwei Nie and Mingxian Fan and Chengjiang Long and Qing Zhang and Jian Zhu and Xuemiao Xu},
      year={2024},
      url={https://proceedings.neurips.cc/paper_files/paper/2024/hash/158f036baa5b80a4fe2af094de8f7539-Abstract-Conference.html},
      booktitle={Advances in Neural Information Processing Systems},
      volume={37},
      pages={11634--11663},
}

@inproceedings{ottpa2026,
      title={{Robust Long-term Test-Time Adaptation for 3D Human Pose Estimation through Motion Discretization}},
      author={Yilin Wen and Kechuan Dong and Yusuke Sugano},
      year={2026},
      url={https://ojs.aaai.org/index.php/AAAI/article/view/38034},
      booktitle={Proceedings of the AAAI Conference on Artificial Intelligence},
      pages={10612--10620},
      volume={40},
      number={13},
      doi={10.1609/aaai.v40i13.38034},
}

@inproceedings{prabhudesai2023diffusiontta,
      title={{Diffusion-TTA: Test-time Adaptation of Discriminative Models via Generative Feedback}},
      author={Mihir Prabhudesai and Tsung-Wei Ke and Alex Li and Deepak Pathak and Katerina Fragkiadaki},
      year={2023},
      url={https://papers.nips.cc/paper_files/paper/2023/hash/38e511a690709603d4cc3a1c52b4a9fd-Abstract-Conference.html},
      booktitle={Advances in Neural Information Processing Systems},
      volume={36},
      pages={17567--17583},
}

@inproceedings{qian2026moro,
  author = {Zhiyin Qian and Siwei Zhang and Bharat Lal Bhatnagar and Federica Bogo and Siyu Tang},
  title = {{Masked Modeling for Human Motion Recovery Under Occlusions}},
  booktitle = {International Conference on 3D Vision},
  year = {2026},
  url = {https://mikeqzy.github.io/MoRo/},
  pages = {717--727},
  doi = {10.1109/3DV69130.2026.00074},
}

@inproceedings{shin2024wham,
      title={{WHAM: Reconstructing World-grounded Humans with Accurate 3D Motion}},
      author={Soyong Shin and Juyong Kim and Eni Halilaj and Michael J. Black},
      year={2024},
      url={https://arxiv.org/abs/2312.07531},
      booktitle={Proceedings of the IEEE/CVF Conference on Computer Vision and Pattern Recognition},
      pages={2070--2080},
}

@inproceedings{stathopoulos2024scorehmr,
      title={{Score-Guided Diffusion for 3D Human Recovery}},
      author={Anastasis Stathopoulos and Ligong Han and Dimitris Metaxas},
      year={2024},
      url={https://arxiv.org/abs/2403.09623},
      booktitle={Proceedings of the IEEE/CVF Conference on Computer Vision and Pattern Recognition},
      pages={906--915},
}

@inproceedings{sun2020ttt,
      title={{Test-Time Training with Self-Supervision for Generalization under Distribution Shifts}},
      author={Yu Sun and Xiaolong Wang and Zhuang Liu and John Miller and Alexei A. Efros and Moritz Hardt},
      year={2020},
      url={https://proceedings.mlr.press/v119/sun20b.html},
      booktitle={Proceedings of the 37th International Conference on Machine Learning},
      pages={9229--9248},
      volume={119},
      series={Proceedings of Machine Learning Research},
}

@inproceedings{sun2025tttlayers,
      title={{Learning to (Learn at Test Time): RNNs with Expressive Hidden States}},
      author={Yu Sun and Xinhao Li and Karan Dalal and Jiarui Xu and Arjun Vikram and Genghan Zhang and Yann Dubois and Xinlei Chen and Xiaolong Wang and Sanmi Koyejo and Tatsunori Hashimoto and Carlos Guestrin},
      year={2025},
      url={https://proceedings.mlr.press/v267/sun25h.html},
      booktitle={Proceedings of the 42nd International Conference on Machine Learning},
      pages={57503--57522},
      volume={267},
      series={Proceedings of Machine Learning Research},
}

@inproceedings{wang2026duomo,
  author = {Yufu Wang and Evonne Ng and Soyong Shin and Rawal Khirodkar and Yuan Dong and Zhaoen Su and Jinhyung Park and Kris Kitani and Alexander Richard and Fabian Prada and Michael Zollh{\"o}fer},
  title = {{{DuoMo}: Dual Motion Diffusion for World-Space Human Reconstruction}},
  booktitle = {Proceedings of the IEEE/CVF Conference on Computer Vision and Pattern Recognition},
  year = {2026},
  url = {https://openaccess.thecvf.com/content/CVPR2026/html/Wang_DuoMo_Dual_Motion_Diffusion_for_World-Space_Human_Reconstruction_CVPR_2026_paper.html},
  pages = {42777--42788},
}

@inproceedings{zhang2024rohm,
      title={{RoHM: Robust Human Motion Reconstruction via Diffusion}},
      author={Siwei Zhang and Bharat Lal Bhatnagar and Yuanlu Xu and Alexander Winkler and Petr Kadlecek and Siyu Tang and Federica Bogo},
      year={2024},
      url={https://arxiv.org/abs/2401.08570},
      booktitle={Proceedings of the IEEE/CVF Conference on Computer Vision and Pattern Recognition},
      pages={14606--14617},
}

@inproceedings{black2023bedlam,
  author = {Black, Michael J. and Patel, Priyanka and Tesch, Joachim and Yang, Jinlong},
  title = {{{BEDLAM}: A Synthetic Dataset of Bodies Exhibiting Detailed Lifelike Animated Motion}},
  booktitle = {Proceedings of the IEEE/CVF Conference on Computer Vision and Pattern Recognition},
  year = {2023},
  pages = {8726--8737}
}

@inproceedings{kaufmann2023emdb,
  author = {Kaufmann, Manuel and Song, Jie and Guo, Chen and Shen, Kaiyue and Jiang, Tianjian and Tang, Chengcheng and Z\'arate, Juan Jos\'e and Hilliges, Otmar},
  title = {{{EMDB}: The Electromagnetic Database of Global 3D Human Pose and Shape in the Wild}},
  booktitle = {Proceedings of the IEEE/CVF International Conference on Computer Vision},
  year = {2023},
  pages = {14632--14643}
}

@inproceedings{rempe2021humor,
  author = {Davis Rempe and Tolga Birdal and Aaron Hertzmann and Jimei Yang and Srinath Sridhar and Leonidas J. Guibas},
  title = {{{HuMoR}: 3D Human Motion Model for Robust Pose Estimation}},
  booktitle = {Proceedings of the IEEE/CVF International Conference on Computer Vision},
  year = {2021},
  url = {https://arxiv.org/abs/2105.04668},
  pages = {11488--11499},
}

@inproceedings{yuan2022glamr,
  author = {Ye Yuan and Umar Iqbal and Pavlo Molchanov and Kris Kitani and Jan Kautz},
  title = {{{GLAMR}: Global Occlusion-Aware Human Mesh Recovery with Dynamic Cameras}},
  booktitle = {Proceedings of the IEEE/CVF Conference on Computer Vision and Pattern Recognition},
  year = {2022},
  url = {https://arxiv.org/abs/2112.01524},
  pages = {11038--11049},
}

@inproceedings{ye2023slahmr,
  author = {Vickie Ye and Georgios Pavlakos and Jitendra Malik and Angjoo Kanazawa},
  title = {{Decoupling Human and Camera Motion from Videos in the Wild}},
  booktitle = {Proceedings of the IEEE/CVF Conference on Computer Vision and Pattern Recognition},
  year = {2023},
  url = {https://arxiv.org/abs/2302.12827},
  pages = {21222--21232},
}

@inproceedings{wang2024tram,
  author = {Yufu Wang and Ziyun Wang and Lingjie Liu and Kostas Daniilidis},
  title = {{{TRAM}: Global Trajectory and Motion of 3D Humans from in-the-wild Videos}},
  booktitle = {Computer Vision -- {ECCV} 2024},
  year = {2025},
  url = {https://link.springer.com/chapter/10.1007/978-3-031-73247-8_27},
  pages = {467--487},
  series = {Lecture Notes in Computer Science},
  volume = {15069},
  publisher = {Springer},
  doi = {10.1007/978-3-031-73247-8_27},
}

@inproceedings{zheng2025diffmesh,
  author = {Ce Zheng and Xianpeng Liu and Qucheng Peng and Tianfu Wu and Pu Wang and Chen Chen},
  title = {{{DiffMesh}: A Motion-aware Diffusion Framework for Human Mesh Recovery from Videos}},
  booktitle = {Proceedings of the IEEE/CVF Winter Conference on Applications of Computer Vision},
  year = {2025},
  url = {https://arxiv.org/abs/2303.13397},
  pages = {4891--4901},
}

@inproceedings{kocabas2021pare,
  author = {Muhammed Kocabas and Chun-Hao P. Huang and Otmar Hilliges and Michael J. Black},
  title = {{{PARE}: Part Attention Regressor for 3D Human Body Estimation}},
  booktitle = {Proceedings of the IEEE/CVF International Conference on Computer Vision},
  year = {2021},
  pages = {11127--11137},
  url = {https://pare.is.tue.mpg.de/}
}

@inproceedings{shi2023phasemp,
  author = {Mingyi Shi and Sebastian Starke and Yuting Ye and Taku Komura and Jungdam Won},
  title = {{{PhaseMP}: Robust 3D Pose Estimation via Phase-conditioned Human Motion Prior}},
  booktitle = {Proceedings of the IEEE/CVF International Conference on Computer Vision},
  year = {2023},
  pages = {14725--14737},
  url = {https://rubbly.cn/publications/phaseMP/}
}

@inproceedings{goel2023humans4d,
  author = {Shubham Goel and Georgios Pavlakos and Jathushan Rajasegaran and Angjoo Kanazawa and Jitendra Malik},
  title = {{Humans in 4D: Reconstructing and Tracking Humans with Transformers}},
  booktitle = {Proceedings of the IEEE/CVF International Conference on Computer Vision},
  year = {2023},
  url = {https://arxiv.org/abs/2305.20091},
  pages = {14783--14794},
}

@article{qiu2026dimo,
  author = {Xuesi Qiu and Zhao Wang and Jun Xiao and Yinyu Nie},
  title = {{{DiMo}: Diffusion Transformers for Monocular Human Motion Estimation in the World System}},
  journal = {Pattern Recognition},
  volume = {173},
  pages = {112884},
  year = {2026},
  doi = {10.1016/j.patcog.2025.112884},
  url = {https://doi.org/10.1016/j.patcog.2025.112884}
}

@inproceedings{lin2025semantics,
  author = {Qiuxia Lin and Rongyu Chen and Kerui Gu and Angela Yao},
  title = {{Semantics-aware Test-time Adaptation for 3D Human Pose Estimation}},
  booktitle = {Proceedings of the 42nd International Conference on Machine Learning},
  volume = {267},
  pages = {37780--37796},
  year = {2025},
  url = {https://proceedings.mlr.press/v267/lin25d.html},
  series = {Proceedings of Machine Learning Research},
}

@article{lin2026practical,
  author = {Qiuxia Lin and Kerui Gu and Linlin Yang and Angela Yao},
  title = {{Online Test-Time Adaptation for 3D Human Pose Estimation: A Practical Perspective with Noisy 2D Labels}},
  journal = {IEEE Transactions on Circuits and Systems for Video Technology},
  volume = {36},
  number = {9},
  pages = {13331--13345},
  year = {2026},
  doi = {10.1109/TCSVT.2026.3693679},
  url = {https://doi.org/10.1109/TCSVT.2026.3693679}
}

@inproceedings{zhang2020iso,
  author = {Jianfeng Zhang and Xuecheng Nie and Jiashi Feng},
  title = {{Inference Stage Optimization for Cross-scenario 3D Human Pose Estimation}},
  booktitle = {Advances in Neural Information Processing Systems},
  volume = {33},
  year = {2020},
  url = {https://papers.nips.cc/paper/2020/hash/1943102704f8f8f3302c2b730728e023-Abstract.html},
  pages = {2408--2419},
}

@inproceedings{weng2022dapa,
  author = {Zhenzhen Weng and Kuan-Chieh Wang and Angjoo Kanazawa and Serena Yeung},
  title = {{Domain Adaptive 3D Pose Augmentation for In-the-wild Human Mesh Recovery}},
  booktitle = {International Conference on 3D Vision},
  year = {2022},
  url = {https://zzweng.github.io/projects/dapa.html},
  pages = {261--270},
  doi = {10.1109/3DV57658.2022.00038},
}

@article{bidulka2025escape,
  author = {Luke Bidulka and Mohsen Gholami and Jiannan Zheng and Martin J. McKeown and Z. Jane Wang},
  title = {{{ESCAPE}: Energy-based Selective Adaptive Correction for Out-of-distribution 3D Human Pose Estimation}},
  journal = {Neurocomputing},
  volume = {611},
  pages = {128605},
  year = {2025},
  doi = {10.1016/j.neucom.2024.128605},
  url = {https://doi.org/10.1016/j.neucom.2024.128605}
}

@inproceedings{chen2026human3r,
  author = {Yue Chen and Xingyu Chen and Yuxuan Xue and Anpei Chen and Yuliang Xiu and Gerard Pons-Moll},
  title = {{{Human3R}: Everyone Everywhere All at Once}},
  booktitle = {International Conference on Learning Representations},
  year = {2026},
  url = {https://arxiv.org/abs/2510.06219},
  pages = {42584--42613},
  volume = {2026},
}

@inproceedings{chen2026ttt3r,
  author = {Xingyu Chen and Yue Chen and Yuliang Xiu and Andreas Geiger and Anpei Chen},
  title = {{{TTT3R}: 3D Reconstruction as Test-Time Training}},
  booktitle = {International Conference on Learning Representations},
  year = {2026},
  url = {https://arxiv.org/abs/2509.26645},
  pages = {50694--50718},
  volume = {2026},
}

@inproceedings{zhang2026lact,
  author = {Tianyuan Zhang and Sai Bi and Yicong Hong and Kai Zhang and Fujun Luan and Songlin Yang and Kalyan Sunkavalli and William Freeman and Hao Tan},
  title = {{Test-Time Training Done Right}},
  booktitle = {International Conference on Learning Representations},
  year = {2026},
  pages = {157604--157638},
  url = {https://proceedings.iclr.cc/paper_files/paper/2026/hash/ffbfff81fb78e4bb558273b91e12e318-Abstract-Conference.html},
  volume = {2026},
}

@article{wang2025tttvideo,
  author = {Renhao Wang and Yu Sun and Arnuv Tandon and Yossi Gandelsman and Xinlei Chen and Alexei A. Efros and Xiaolong Wang},
  title = {{Test-Time Training on Video Streams}},
  journal = {Journal of Machine Learning Research},
  year = {2025},
  volume = {26},
  number = {9},
  pages = {1--29},
  url = {https://jmlr.org/papers/v26/24-0439.html}
}

@inproceedings{wang2021tent,
  author = {Dequan Wang and Evan Shelhamer and Shaoteng Liu and Bruno Olshausen and Trevor Darrell},
  title = {{{Tent}: Fully Test-Time Adaptation by Entropy Minimization}},
  booktitle = {International Conference on Learning Representations},
  year = {2021},
  url = {https://openreview.net/forum?id=uXl3bZLkr3c}
}

@inproceedings{hu2022lora,
  author = {Edward J. Hu and Yelong Shen and Phillip Wallis and Zeyuan Allen-Zhu and Yuanzhi Li and Shean Wang and Lu Wang and Weizhu Chen},
  title = {{{LoRA}: Low-Rank Adaptation of Large Language Models}},
  booktitle = {International Conference on Learning Representations},
  year = {2022},
  url = {https://openreview.net/forum?id=nZeVKeeFYf9}
}

@article{loper2015smpl,
  author = {Matthew Loper and Naureen Mahmood and Javier Romero and Gerard Pons-Moll and Michael J. Black},
  title = {{{SMPL}: A Skinned Multi-Person Linear Model}},
  journal = {ACM Transactions on Graphics},
  volume = {34},
  number = {6},
  pages = {248:1--248:16},
  year = {2015},
  url = {https://smpl.is.tue.mpg.de/}
}

@inproceedings{pavlakos2019smplx,
  author = {Georgios Pavlakos and Vasileios Choutas and Nima Ghorbani and Timo Bolkart and Ahmed A. A. Osman and Dimitrios Tzionas and Michael J. Black},
  title = {{Expressive Body Capture: {3D} Hands, Face, and Body from a Single Image}},
  booktitle = {Proceedings of the IEEE/CVF Conference on Computer Vision and Pattern Recognition},
  pages = {10975--10985},
  year = {2019},
  url = {https://smpl-x.is.tue.mpg.de/}
}

@inproceedings{mahmood2019amass,
  author = {Naureen Mahmood and Nima Ghorbani and Nikolaus F. Troje and Gerard Pons-Moll and Michael J. Black},
  title = {{{AMASS}: Archive of Motion Capture as Surface Shapes}},
  booktitle = {Proceedings of the IEEE/CVF International Conference on Computer Vision},
  pages = {5442--5451},
  year = {2019},
  url = {https://amass.is.tue.mpg.de/}
}

@inproceedings{song2021ddim,
  author = {Jiaming Song and Chenlin Meng and Stefano Ermon},
  title = {{Denoising Diffusion Implicit Models}},
  booktitle = {International Conference on Learning Representations},
  year = {2021},
  url = {https://arxiv.org/abs/2010.02502}
}

@inproceedings{peebles2023dit,
  author = {William Peebles and Saining Xie},
  title = {{Scalable Diffusion Models with Transformers}},
  booktitle = {Proceedings of the IEEE/CVF International Conference on Computer Vision},
  pages = {4195--4205},
  year = {2023},
  url = {https://openaccess.thecvf.com/content/ICCV2023/html/Peebles_Scalable_Diffusion_Models_with_Transformers_ICCV_2023_paper.html}
}

@inproceedings{kingma2015adam,
  author = {Diederik P. Kingma and Jimmy Ba},
  title = {{{Adam}: A Method for Stochastic Optimization}},
  booktitle = {International Conference on Learning Representations},
  year = {2015},
  url = {https://arxiv.org/abs/1412.6980}
}

@article{feng2026wamttt,
  author = {Yusen Feng and Bingchen Han and Jiangran Lyu and Kai Liu and Yixin Zheng and Yuxuan Wan and Weiheng Liu and Sun Han and Ruiqin Li and Yulong Zhang and Fangfu Liu and Xuesong Shi and Libin Liu and Yizhou Wang and Zhizheng Zhang and He Wang},
  title = {{{WAM-TTT}: Steering World-Action Models by Watching Human Play at Test Time}},
  journal = {arXiv preprint arXiv:2607.06988},
  year = {2026},
  url = {https://arxiv.org/abs/2607.06988}
}

@inproceedings{shen2025adhmr,
  author = {Wenhao Shen and Wanqi Yin and Xiaofeng Yang and Cheng Chen and Chaoyue Song and Zhongang Cai and Lei Yang and Hao Wang and Guosheng Lin},
  title = {{{ADHMR}: Aligning Diffusion-based Human Mesh Recovery via Direct Preference Optimization}},
  booktitle = {Proceedings of the 42nd International Conference on Machine Learning},
  volume = {267},
  pages = {54632--54643},
  year = {2025},
  url = {https://proceedings.mlr.press/v267/shen25m.html},
  series = {Proceedings of Machine Learning Research},
}

@article{xu2026dreamhmr,
  author = {Zhengjie Xu and Ruihao Gong and Xianglong Liu},
  title = {{{DreamHMR}: From Video Generation to Human Motion Modeling via Structural Focusing}},
  journal = {arXiv preprint arXiv:2610.20124},
  year = {2026},
  url = {https://arxiv.org/abs/2610.20124}
}

@inproceedings{wang2025prompthmr,
  author = {Yufu Wang and Yu Sun and Priyanka Patel and Kostas Daniilidis and Michael J. Black and Muhammed Kocabas},
  title = {{PromptHMR: Promptable Human Mesh Recovery}},
  booktitle = {Proceedings of the IEEE/CVF Conference on Computer Vision and Pattern Recognition},
  pages = {1148--1159},
  year = {2025},
  url = {https://openaccess.thecvf.com/content/CVPR2025/html/Wang_PromptHMR_Promptable_Human_Mesh_Recovery_CVPR_2025_paper.html}
}

@inproceedings{patel2025camerahmr,
  author = {Priyanka Patel and Michael J. Black},
  title = {{CameraHMR: Aligning People with Perspective}},
  booktitle = {International Conference on 3D Vision},
  year = {2025},
  url = {https://arxiv.org/abs/2411.08128},
  pages = {1562--1571},
  doi = {10.1109/3DV66043.2025.00146},
}
}

\clearpage
\appendix
\setcounter{page}{1}
\renewcommand{\thepage}{S\arabic{page}}
\setcounter{equation}{0}
\renewcommand{\theequation}{S\arabic{equation}}
\renewcommand{\theHequation}{supp.\arabic{equation}}
\setcounter{table}{0}
\renewcommand{\thetable}{S\arabic{table}}
\renewcommand{\theHtable}{supp.\arabic{table}}
\setcounter{figure}{0}
\renewcommand{\thefigure}{S\arabic{figure}}
\renewcommand{\theHfigure}{supp.\arabic{figure}}
\setcounter{algorithm}{0}
\renewcommand{\thealgorithm}{S\arabic{algorithm}}
\providecommand{\theHalgorithm}{\arabic{algorithm}}
\renewcommand{\theHalgorithm}{supp.\arabic{algorithm}}
\maketitlesupplementary

\section{Support Design and Test-Time Training}
\label{app:support}

\subsection{Support selection and supervision}

Online supervision comes from estimated two-dimensional observations of the deployment video, while three-dimensional labels enter only the training outer objective and evaluation.
For natural occlusions, $D$ denotes missing evidence without requiring a ground-truth segmentation, whereas training episodes use explicit RGB deployment masks.

The recovery targets $\mathcal M_i$ are the reliable pre-mask observations erased by the additional mask $S_i$, and the anchors satisfy $\mathcal B_i\subseteq\mathcal O\setminus\mathcal M_i$.
Saved observations remain the targets even if the frontend predicts new locations after masking, and every reliable observation hit by $S_i$ is included, including points on neighboring parts.
GENMO additionally requires anchors to remain reliable after support re-extraction.
RGB pixels are erased before affected detections, features, and conditions are recomputed, and DuoMo also recomputes the camera-space reconstruction and lifted proposal.
Each support retains its own baseline root and sampling initialization throughout adaptation.

GENMO considers the left and right arms (shoulder, elbow, wrist) and legs (hip, knee, ankle) in COCO17.
It prioritizes the longest consecutive unreliable interval, then the missing-observation fraction, with deterministic tie-breaking.
Support duration follows that interval, bounded to 0.25--2 seconds, and windows are drawn from reliable observations of the same part using confidence threshold 0.55.
Different support seeds may yield overlapping windows.
DuoMo prioritizes the mean missing-observation fraction. Its Historical training policy uses a one-second capsule-shaped RGB deployment mask. The two support durations are the median length of the selected limb's low-visibility intervals and half that length.

\subsection{Alignment and valid recovery tasks}
\label{app:alignment}

The normalized coordinates and anchor centers follow main-paper \cref{eq:anchor_centers}.
Scale fitting in main-paper \cref{eq:anchor_scale} minimizes the confidence-weighted squared distance between centered anchors over one scalar scale.
The implementation clamps the scale from below at $10^{-6}$ and uses $\delta=10^{-8}$ for numerical validity, estimating scale only with at least six anchors and centered prediction variance above $\delta$.
Otherwise, scale is one and translation alignment is retained.
A target frame with no valid anchor is rejected.
No rotation is fitted, and centers and scales remain differentiable, allowing recovery gradients to flow through predictions at both recovery-target and anchor locations while the saved observations remain fixed.

The recovery and visible-anchor penalties use the smoothed distance in main-paper \cref{eq:recovery_objective,eq:visible_objective}.
Recovery targets have equal weight within their point--time set, while confidence weights enter anchor fitting.
The visible term evaluates unaligned, normalized projections, with weights of zero for DuoMo and one for GENMO.
Each support contributes its own mean, giving supports equal weight independently of their target counts.
These online losses use no three-dimensional labels, temporal penalties, contact terms, or weight-norm penalties, while native guidance remains part of the backbone's generation process.

\subsection{Complete procedure}
\label{app:algorithm}

In \cref{alg:full_procedure}, $F$ denotes complete generation with fixed-root decoding, and $\mathcal L_{\mathrm{TTT}}$ is the support loss defined in \cref{eq:online_objective} of the main paper.
Invalid targets, missing anchors, invalid projection geometry, and non-finite gradients or outputs trigger a return to the frozen prediction when it is available.
The reason is recorded, and a case with no valid prediction is counted separately as a failure.
The output step is fixed before evaluation.

\begin{algorithm*}[t]
\caption{Video-specific TTT and update-basis training}
\label{alg:full_procedure}
\small
\begin{algorithmic}[1]
\Require Frozen frontend $\Phi$, backbone $\theta$, support count $N$, update count $K$, inner rate $\eta$
\Function{Adapt}{$V_D,A$}
    \State Extract $C_D=\Phi(V_D)$ and save fixed observations $(y,c,\mathcal O)$
    \State Fix the deployment sampling initialization $\xi_D$ and its frozen root trajectory $r_D^0$
    \For{$i=1,\ldots,N$}
        \State Select $S_i$ from reliable part windows and compute $C_i=\Phi(\operatorname{Mask}(V_D,S_i))$
        \State Form newly erased targets $\mathcal M_i$ and remaining anchors $\mathcal B_i$
        \State Fix the sampling initialization $\xi_i$ and obtain the frozen root trajectory $r_i^0$ for support $i$
    \EndFor
    \State $W_0\gets0$
    \For{$k=0,\ldots,K-1$}
        \State Generate $F_{\theta,A,W_k}(C_i;\xi_i)$ with root trajectory $r_i^0$ for each support $i$
        \State Compute the mean support loss $\mathcal L_{\mathrm{TTT}}$
        \State $W_{k+1}\gets W_k-\eta\nabla_{W_k}\mathcal L_{\mathrm{TTT}}$
    \EndFor
    \State \Return $(W_K,C_D,\xi_D,r_D^0)$
\EndFunction
\Function{Test}{$V_D,A$}
    \State $(W_K,C_D,\xi_D,r_D^0)\gets\Call{Adapt}{V_D,A}$
    \State \Return $F_{\theta,A,W_K}(C_D;\xi_D)$ with root trajectory $r_D^0$
\EndFunction
\Procedure{MetaTrain}{$\mathcal D_{\mathrm{train}}$}
    \State Initialize $A$ by reduced QR of a fixed-seed Gaussian matrix
    \For{training episode $(V_D,X_D^*,D)$}
        \State $(W_K(A),C_D,\xi_D,r_D^0)\gets\Call{Adapt}{V_D,A}$
        \State Reconstruct $\hat X_D=F_{\theta,A,W_K(A)}(C_D;\xi_D)$ with root $r_D^0$ and evaluate $\mathcal L_{\mathrm{meta}}(\hat X_D,X_D^*,D)$
        \State Differentiate through the updates to obtain $G_A=d\mathcal L_{\mathrm{meta}}/dA$
        \State Clip $\|G_A\|$ at 1 and update $A$ with Adam
    \EndFor
    \State \Return $A$
\EndProcedure
\end{algorithmic}
\end{algorithm*}

\section{Training and Backbone Details}
\label{app:implementation}

\subsection{Reference configurations}

A Gaussian $d\times r$ matrix with seed 20261005 is factorized by reduced QR to initialize $A_0$.
Fixed-Basis TTT retains $A_0$, while Meta learns $A$ without re-orthogonalization or an orthogonality penalty, and both reset $W_0=0$ for each episode or video.
\Cref{tab:supp_settings} gives the reference settings.
The outer optimizer is Adam with learning rate $3\times10^{-4}$, betas $(0.9,0.999)$, epsilon $10^{-8}$, zero weight decay, and gradient-norm clipping at 1.
All Meta configurations use final checkpoints after 1,024 optimizer updates, with seeds 11, 29, and 47 evaluated separately.

\begin{table}[t]
\centering
\small
\setlength{\tabcolsep}{4pt}
\begin{tabular}{@{}lcc@{}}
\toprule
Setting & DuoMo & GENMO \\
\midrule
2D observations & 595 points & COCO17 \\
Feature dimension $d$ & 512 & 1024 \\
Rank $r$ & 96 & 96 \\
Supports $N$ / updates $K$ & 2 / 3 & 2 / 3 \\
Inner learning rate & 0.00696814 & 0.03 \\
Visible weight $\lambda_{\mathrm{vis}}$ & 0 & 1 \\
Outer regions & $\mathcal H$ & $\mathcal H,\mathcal C$ \\
Outer weights & 1 & $\tfrac12,\tfrac12$ \\
Outer distance & Smoothed $\ell_2$ & $\ell_2$ \\
Sampling steps & 50 & 50 \\
\bottomrule
\end{tabular}
\caption{\textbf{Reference configurations.} The inner optimizer is unclipped SGD, and the root trajectory is frozen.}
\label{tab:supp_settings}
\end{table}

\subsection{Training data and sampling}
\label{app:training_data}

The BEDLAM training manifest contains 931 target-specific clips from 770 RGB recordings in 25 source groups.
Groups connect samples sharing motion, identity, recording, or camera identifiers and are disjoint from the 21 validation groups (46 target clips) and ten development-confirmation groups (ten clips) that form the development set.
These are project-specific partitions.

DuoMo's Historical pool contains 1,862 arm/leg conditions, and hierarchical source--motion--condition sampling allows repeated episodes.
For seeds 11/29/47, the 1,024 successful optimizer updates visit 75/79/76 distinct clips and 109/112/111 distinct conditions.
GENMO's eligibility checks retain 1,833 conditions from 920 clips, with 603 motion and 122 identity identifiers across the same 25 training groups.
Each seed first visits every eligible clip, then unused conditions while balancing arm and leg tasks, covering all 920 clips and 1,024 distinct conditions.
Matched training controls reuse the sequence of episodes that produced these optimizer updates, excluding skipped episodes.
The update budget counts optimization steps rather than independent videos or convergence, and the two backbones are not compared under matched training coverage.

Outer labels match the deployment person and frame indices, and both objectives use root-centered 595-point surfaces as in main-paper \cref{eq:outer_region_losses}.
GENMO maps its decoded mesh to these points and regresses their root, while DuoMo uses its generated surface and frozen root for the same input.
Targets use their paired stored roots.
The training complement $\mathcal C=\mathcal V_{\mathrm{GT}}\setminus\mathcal H$ includes valid out-of-image labels and differs from the projection-domain Clear metric in \cref{app:controlled_metrics}.
The DuoMo smoothing constant is $10^{-3}$ meters, whereas its online counterpart operates in normalized image coordinates.

\subsection{Second-order differentiation}
\label{app:meta_derivatives}

Main-paper \cref{eq:meta_total_gradient,eq:meta_sensitivity} give the update dependence.
For the reverse implementation, let $a=\operatorname{vec}(A)$, $w_k=\operatorname{vec}(W_k)$, $g_k=\nabla_{w_k}\mathcal L_{\mathrm{TTT}}$, $H_{ww,k}=\partial g_k/\partial w_k$, and $H_{wa,k}=\partial g_k/\partial a$.
Initialize $v_K=\partial_{w_K}\mathcal L_{\mathrm{meta}}$ and $\bar a_K=\partial_a\mathcal L_{\mathrm{meta}}$, holding the other argument fixed.
For $k=K-1,\ldots,0$,
\begin{equation}
\begin{aligned}
\bar a_k&=\bar a_{k+1}-\eta H_{wa,k}^{\top}v_{k+1},\\
v_k&=v_{k+1}-\eta H_{ww,k}^{\top}v_{k+1}.
\end{aligned}
\label{eq:supp_reverse_recursion}
\end{equation}
Both right-hand sides use $v_{k+1}$.
Since $w_0=0$ is independent of $a$, the final gradient is $\bar a_0$, including the direct term initialized in $\bar a_K$.

DuoMo retains the unrolled update graph, whereas GENMO stores numerical inner states and recomputes support losses in reverse order to evaluate derivative products without materializing Hessians.
With two supports, it distributes their losses over two devices and averages gradients and derivative products.
The deployment outer loss is evaluated once, and its gradients with respect to the basis and final fast weights are shared between the devices.
Support count remains distinct from device count.

In DuoMo's reprojection guidance, the pretrained computation treats the pose and root terms as constants, while the guidance correction itself remains in the differentiated sampling graph.
For its acceleration norm, we preserve the forward value and first-order gradient rule, using a zero subgradient and zero subsequent derivatives at zero norm.
For positive norms below $10^{-6}\,\mathrm{m/s^2}$, the denominator retains the original norm value while its derivative is suppressed during higher-order differentiation.
This rule modifies denominator differentiation near zero and does not bound the entire Hessian.
The main-paper derivative products refer to this explicitly defined sampling graph.
GENMO's reverse recomputation retains the complete dependence through its implemented SGD updates, including their second-order terms.

\subsection{Generation and root preservation}

DuoMo uses its released camera-space and world-space checkpoints, with fast weights inserted only in the final world denoiser block.
Its full-mesh converter is frozen and is not used for online recovery or Meta losses.
Each support's native guidance is computed within its own sequence.

GENMO uses the GEM-SMPL checkpoint with CFG scale 2.5 and deterministic DDIM transitions, omitting inverse-kinematics postprocessing.
Execution is FP32 with TF32 disabled.
Decoded camera-space bodies are lifted by the supplied transforms.
Root preservation follows main-paper \cref{eq:fixed_root_policy}.
GENMO compensates the predicted shape's rest-pelvis offset with
\begin{equation}
\mathrm{transl}_t=r_{\mathrm{camera},t}^{0}-r_{\mathrm{rest},t}(\hat\beta).
\label{eq:supp_pelvis_compensation}
\end{equation}
Shape, pose, and global orientation may change, while each branch retains its own baseline root.
A derived SMPL evaluation joint can still shift after mesh conversion, so decoded joint changes are not evidence of root-trajectory learning.

\FloatBarrier
\begingroup
\setlength{\textfloatsep}{12pt plus 2pt minus 2pt}
\setlength{\dbltextfloatsep}{14pt plus 2pt minus 2pt}
\raggedbottom

\section{Evaluation Protocol and Statistics}
\label{app:evaluation}

A condition pairs a target-person clip with a specified deployment mask.
Source groups link clips that share an identifier for motion, identity, recording, or camera.
The BEDLAM development set has 224 conditions from 31 source groups.
The held-out set has 84 conditions from seven sources selected before reconstruction, excluding this project's training and historical method-selection sources.
Each held-out source group contributes four limbs at three deployment-mask durations (0.5, 1, and 2 seconds).
Backbone pretraining overlap is unverified.
Both backbones receive the same deployment RGB masks before condition re-extraction.

\subsection{Matched comparisons}
\label{app:matched_settings}

Frozen uses $W=0$, Fixed-Basis TTT retains $A_0$, and Meta + TTT uses the final learned basis.
Within each backbone, Fixed and Meta share supports, initialization noise, learning rate, online loss, and output step.
Reference TTT uses $N=2$, $K=3$, rank 96, and complete 50-step support and deployment generation, with the backbone, camera inputs, and baseline root trajectories fixed.
Training controls match 1,024 optimizer updates and seed-specific episode orders.
Test three-dimensional labels are excluded from support construction, updates, and output or checkpoint selection.

\subsection{Controlled full-mesh metrics}
\label{app:controlled_metrics}

Evaluation uses all 10,475 decoded SMPL-X vertices.
We independently root-center prediction and ground truth by mapping the full mesh to 595 surface points and subtracting the pelvis estimated by row 12 of the joint regressor (zero-based), without rotation, scale, or Procrustes fitting.
Full-mesh validity follows the full body and frame labels, rather than validity inferred from the sparse training surface.

Let $\mathcal E$ contain valid ground-truth points with finite projections, depth $z>0.01$\,m, and image coordinates $0\leq x<W$, $0\leq y<H$.
The fixed deployment mask is queried at floor-rasterized coordinates with zero margin.
Hidden is $\mathcal H=\mathcal E\cap D$ and Clear is $\mathcal C=\mathcal E\setminus D$.
All includes every valid finite three-dimensional label, including out-of-image points, so Hidden and Clear need not partition All.
Clear is not a physical-visibility annotation.
For centered full-mesh residuals $e_{tp}=(\hat X_{tp}-\hat r_t)-(X^*_{tp}-r_t^*)$, the error in region $R$ is
\begin{equation}
E_R=\frac{1000}{|R|}\sum_{(t,p)\in R}\|e_{tp}\|_2,
\label{eq:supp_full_mesh_metric}
\end{equation}
in millimeters.
Regions are determined independently of the prediction.
Nonfinite predictions are failures, not grounds for deleting difficult evaluation points.

\subsection{EMDB geometry and motion metrics}
\label{app:real_metrics}

The custom known-camera EMDB-1 track has 17 sequences from eight subjects (P1, P2, P3, P5, P6, P7, P8, P9) and 210 chunks of at most 120 frames.
Deployment inputs use the original RGB videos without artificial deployment masks, and only TTT supports receive additional RGB masking.
Each chunk resets the fast weights.
Short final chunks may reuse context, but each source frame is assigned to one window for evaluation and is scored only once.
Cameras use the first-camera world frame, and valid-frame annotations enter evaluation only.
This is not the official full-sequence benchmark.
The body-model files used here have not been independently verified as identical to those in the official benchmark release.

We convert SMPL-X predictions to the 6,890-vertex SMPL topology with the SMPL-X to SMPL vertex mapping, while native SMPL outputs retain their correspondence.
Predicted joints use the common neutral SMPL24 regressor, and ground truth uses the paired 6,890-vertex and 24-joint annotations.
DuoMo local scores use the decoded final world-stage output. For GENMO, we lift predictions with the supplied extrinsics and omit inverse-kinematics postprocessing.
These custom outputs and windowed evaluation differ from the original benchmark pipelines.
DuoMo uses world-guidance weights $[1,200,0]$ with unknown height, and its mesh export retains per-frame shape predictions.
These settings are shared by Frozen, Fixed-Basis TTT, and Meta + TTT.
Local errors independently subtract the midpoint of hip joints 1 and 2 (zero-based), and PA-MPJPE additionally fits a proper positive-scale similarity transform per frame.

Main-paper Table~\ref{tab:real_video} uses the valid evaluation frames shared by all 15 prediction configurations for each metric: five configurations per backbone (Frozen, Fixed, three Meta seeds), plus WHAM, GVHMR, CycleAdapt, PromptHMR, and CameraHMR.
Position metrics have 23,719 frames from 204 chunks, and acceleration error has 23,311 valid three-frame centers.
An invalid PA fit does not discard finite position errors.
Absolute errors are frame-weighted.
The comparison methods retain their native inputs and computation, so these results compare reconstruction systems without isolating individual components under matched inputs.

Acceleration Error compares world-space SMPL24 accelerations without per-frame centering.
Temporal metrics use timestamps and consecutive valid source frames, evaluating only temporal centers assigned to each chunk without crossing chunk resets.
WA-MPJPE$_{100}$ fits a proper positive-scale similarity transform over the complete window, while W-MPJPE$_{100}$ fits it on the first two frames.
Continuous valid runs are divided into 100-frame windows, retaining final windows with at least two frames.

Jitter is the mean norm of third finite differences of world-space SMPL24 joints, multiplied by FPS cubed and divided by 10, in units of $10\,\mathrm{m/s^3}$.
All accepted intervals are 30\,FPS.
Foot Sliding measures predicted displacement of SMPL vertices 3216, 3387, 6617, and 6787 when their ground-truth displacement is below 0.01\,m/frame, and is reported in mm/frame.
These ground-truth contact proxies are evaluation-only.
The ten backbone prediction configurations used by main-paper Table~\ref{tab:real_motion} share 204 chunks, 23,719 position frames, and 23,101 valid four-frame intervals for Jitter.
Foot Sliding uses 45,037 samples satisfying this foot-contact criterion in 193 chunks, while the other 11 chunks have no such samples and are not assigned zero sliding.
This track has no natural-occlusion partitions, so MVE measures whole-body reconstruction.

\subsection{External reconstruction references}
\label{app:external_references}

PromptHMR uses the released image model with bounding-box prompts only, without language, interaction, mask, or keypoint prompts.
CameraHMR uses its SMPL predictor and HumanFoV, without CamSMPLify or temporal smoothing.
Both run frame by frame using the same predicted GVHMR person tracks, with no ground-truth boxes, pose, shape, or height.
PromptHMR receives the provided camera intrinsics, while CameraHMR estimates intrinsics through HumanFoV.
Known extrinsics lift their camera-space predictions into the chunk's first-camera frame while preserving predicted translation.
Inference uses FP32 with TF32 disabled and batch size four, without test-time parameter updates.
Their preprocessing and camera information differ from the other systems despite sharing the evaluator.

We use a publicly mirrored copy of the pretrained CameraHMR weights. Its bytewise equivalence to the publisher's checkpoint remains unverified.
Both systems produce finite predictions for all 210 chunks.

CameraHMR's 155.440\,m/s$^2$ acceleration error includes its predicted translation and is not a root-centered pose-acceleration metric.
These results do not isolate the contributions of camera prediction and pose estimation.

\subsection{Aggregation, uncertainty, and missing data}
\label{app:statistics}

Improvement is $\Delta E=E_{\mathrm{reference}}-E_{\mathrm{candidate}}$.
Controlled scores average points and frames within a condition, conditions within a source, and sources equally, whereas EMDB paired scores average chunks equally within each subject and subjects equally.
Consequently, subject-equal gains differ from differences between frame-weighted main-table errors.
Confidence intervals use 10,000 paired source/subject bootstrap resamples with seed 20261029.
Meta groupwise gains first average seeds 11, 29, and 47, without mesh ensembling.
Frames and seed--condition pairs are not independent bootstrap units.

Source/subject wins count groups with mean gain above $10^{-6}$\,mm.
The degradation rate measures condition-level worsening greater than 5\,mm relative to Frozen, weighting conditions within sources or subjects equally and then groups and Meta seeds equally.
It uses Hidden PVE for controlled data and whole-body MVE for EMDB.
Meta ECDFs average seed-specific, source-weighted condition-level ECDFs, retaining seed-specific tails.
Highlighting uses reported precision, includes ties, and does not denote significance.

All evaluation conditions remain in the reported counts.
If support construction fails, or adaptation yields invalid geometry or non-finite values, the method returns the same-input frozen prediction and records the reason.
A large error on an otherwise valid prediction does not trigger a fallback.
These baseline returns remain in the error statistics when the returned prediction is valid.
Inputs without a valid prediction are counted separately, and NA denotes an available prediction with an empty metric domain.
Counts across training seeds use the union of affected conditions and need not be mutually exclusive, so a count is not a per-run numerical-failure rate.

\FloatBarrier
\section{Supplementary Reconstruction Results}
\label{app:main_uncertainty}

\subsection{Controlled-occlusion gains}

\Cref{tab:supp_controlled_ci} supplements main-paper Table~\ref{tab:controlled}, retaining separate source groups for the development and held-out sets and following the interval procedure in \cref{app:statistics}.

\begin{table}[H]
\centering
\small
\setlength{\tabcolsep}{3pt}
\begin{tabular}{@{}llrr@{}}
\toprule
Backbone & Method & $\Delta$PVE-H & 95\% CI \\
\midrule
\multicolumn{4}{@{}l}{\textit{Development set: 31 source groups}}\\
\multirow{2}{*}{DuoMo}
& Fixed & 1.901 & [1.061, 3.056] \\
& Meta & \textbf{2.418} & [1.189, 4.175] \\
\multirow{2}{*}{GENMO}
& Fixed & \textbf{2.297} & [0.179, 4.905] \\
& Meta & 2.282 & [0.537, 4.676] \\
\midrule
\multicolumn{4}{@{}l}{\textit{Held-out source groups: seven groups}}\\
\multirow{2}{*}{DuoMo}
& Fixed & 0.063 & [0.010, 0.154] \\
& Meta & \textbf{0.127} & [0.012, 0.311] \\
\multirow{2}{*}{GENMO}
& Fixed & \textbf{1.289} & [0.175, 3.131] \\
& Meta & 0.871 & [0.174, 2.020] \\
\bottomrule
\end{tabular}
\caption{\textbf{Paired Hidden PVE gains over Frozen (mm).} Fixed and Meta denote Fixed-Basis TTT and Meta + TTT. Bold marks the larger mean within each backbone and panel, not significance.}
\label{tab:supp_controlled_ci}
\end{table}

\subsection{Basis learning and training components}

\Cref{tab:supp_meta_ci} separates Meta increments over matched fixed bases from changes between learned configurations, with Visible held fixed in Hidden-versus-Balanced comparisons.
Changing Visible also changes training's inner loop, the test-time objective, and the learned basis, so it is not a test-time-only intervention.
On the development set, DuoMo improves Hidden PVE over Fixed. GENMO's balanced Meta model with the visible-anchor loss improves Clear and All PVE over Fixed, with a near-zero Hidden gain estimate and a confidence interval spanning zero.

\begin{table}[H]
\centering
\small
\setlength{\tabcolsep}{1.5pt}
\begin{tabular}{@{}lccrr@{}}
\toprule
Configuration & Vis. & Region & $\Delta$PVE & 95\% CI \\
\midrule
\multicolumn{5}{@{}l}{\textit{(a) Meta vs. matched Fixed-Basis TTT}}\\
DuoMo Hidden & Off & H & 0.517 & [0.064, 1.151] \\
GENMO Hidden & Off & H & $-0.339$ & [$-1.320,0.509$] \\
GENMO Balanced & Off & H & 0.229 & [$-0.438,0.840$] \\
GENMO Hidden & On & H & $-0.323$ & [$-1.103,0.461$] \\
GENMO Balanced & On & H & $-0.015$ & [$-0.619,0.622$] \\
GENMO Balanced & On & Clear & 0.390 & [0.068, 0.766] \\
GENMO Balanced & On & All & 0.368 & [0.043, 0.739] \\
\midrule
\multicolumn{5}{@{}l}{\textit{(b) Direct GENMO Meta comparisons}}\\
Hidden $\to$ Balanced & Off & H & 0.568 & [0.118, 1.259] \\
Hidden $\to$ Balanced & On & H & 0.308 & [$-0.048,0.760$] \\
Hidden & Off $\to$ On & H & 1.451 & [0.461, 2.432] \\
Balanced & Off $\to$ On & H & 1.190 & [0.306, 2.023] \\
\bottomrule
\end{tabular}
\caption{\textbf{Paired effects of basis learning and training components (mm).} Meta configurations use 1,024 optimizer updates, matched episode orders, and three seeds on development data. Vis. denotes the anchor term in both training's inner loop and test-time updates.}
\label{tab:supp_meta_ci}
\end{table}

\subsection{Subject-paired EMDB gains}

\Cref{tab:supp_root_benefit} reports subject-equal MVE gains, complementing the frame-weighted absolute errors in main-paper Table~\ref{tab:real_video}.
Both TTT variants improve over Frozen on this custom track.
For Meta relative to Fixed, the additional gain is 0.034\,mm for DuoMo (95\% CI $[-0.059,0.132]$, five of eight subjects improve) and $-0.634$\,mm for GENMO (95\% CI $[-0.980,-0.276]$, two of eight improve).
The former is uncertain and the latter negative, so total TTT gains do not establish consistent additional benefit from basis learning.

\begin{table}[H]
\centering
\small
\setlength{\tabcolsep}{3pt}
\begin{tabular}{@{}llrrr@{}}
\toprule
Backbone & Method & $\Delta$MVE [95\% CI] & Wins & Deg. \\
\midrule
\multirow{2}{*}{DuoMo}
& Fixed & 0.173 [0.084, 0.260] & \textbf{87.5} & \textbf{0.000} \\
& Meta & \textbf{0.207} [0.029, 0.392] & 75.0 & 0.198 \\
\multirow{2}{*}{GENMO}
& Fixed & \textbf{2.947} [1.504, 4.373] & \textbf{75.0} & 2.432 \\
& Meta & 2.314 [1.223, 3.386] & \textbf{75.0} & \textbf{1.168} \\
\bottomrule
\end{tabular}
\caption{\textbf{Subject-paired MVE gains over Frozen (mm).} Wins and degradation are percentages under \cref{app:statistics}. Results use the 204 chunks evaluable for all compared methods.}
\label{tab:supp_root_benefit}
\end{table}

\section{Additional Controls}
\label{app:additional_results}

\subsection{Self-supervision and cross-video supports}
\label{app:support_controls}

Main-paper Table~\ref{tab:support_ablation} changes one online component with a fixed basis.
Direct 2D removes alignment, Translation only retains translation fitting, and w/o visible term removes GENMO's unaligned anchor loss.

Cross-video donors come from the training pool.
Selection excludes the receiving source group and shared motion, person, recording, camera, or candidate identifiers.
Donors must match the two selected support parts and are ranked by summed absolute log-duration ratios, then log-target-count ratios, with ties resolved deterministically using sample hashes.
The donor supplies complete conditions, observations, and camera geometry for adaptation, while final reconstruction uses the receiving video's deployment conditions.
Duration and target-count matching are approximate.

\subsection{Direct motion-state optimization}

This control keeps the denoiser and $W=0$ fixed and optimizes the final motion state for ten SGD updates without supports.
DuoMo updates the non-root channels of its native output, and GENMO updates its native motion state before body decoding.
Both retain the same-input baseline root and use an unaligned, normalized two-dimensional recovery loss on reliable deployment observations.
Learning rates are selected separately per backbone from $\{10^{-4},10^{-3},10^{-2},10^{-1}\}$ on 24 deterministically selected training conditions (12 arm, 12 leg), minimizing source-equal Hidden 595-point error on the common evaluable calibration set.
Ties select the smaller rate.
Three-dimensional training labels score calibration outputs only, without entering the state updates.

\begin{table*}[t]
\centering
\small
\setlength{\tabcolsep}{7pt}
\begin{tabular}{@{}lrrrrr@{}}
\toprule
Backbone & $\Delta$PVE-H (mm)$\uparrow$ & 95\% CI & $\Delta$PVE-Clear & $\Delta$PVE-All & Deg. (\%)$\downarrow$ \\
\midrule
DuoMo & $-1.898$ & [$-3.058,-1.056$] & $-0.850$ & $-0.891$ & 0.0 \\
GENMO & $-2.272$ & [$-4.899,-0.153$] & 0.267 & 0.187 & 0.0 \\
\bottomrule
\end{tabular}
\caption{\textbf{Motion-state optimization on observed BEDLAM development data.} Gains in mm are relative to each backbone's default Fixed-Basis TTT, while degradation is relative to Frozen. This control changes the update variable and observation task together.}
\label{tab:supp_state}
\end{table*}

\section{Update Analyses and Qualitative Details}
\label{app:curves}

\subsection{Update count and training seeds}

\Cref{fig:supp_duomo_updates} complements the main-paper GENMO analysis.
DuoMo's mean Hidden error continues improving through $K=10$, whereas GENMO's mean correction diminishes after additional updates.
At $K=3$, the $>5$\,mm Hidden degradation rates for Fixed and Meta are 1.0\% and 2.0\% for DuoMo and 16.1\% and 12.8\% for GENMO, as reported in the main paper.
Loss ratios and mesh scores refer to the same state $W_K$.
DuoMo has defined loss ratios for 215/224 conditions and mesh errors for 224/224, versus 205/224 and 223/224 for GENMO.
Undefined ratios are not filled with zero.

\begin{figure*}[t]
\centering
\includegraphics[width=0.96\textwidth]{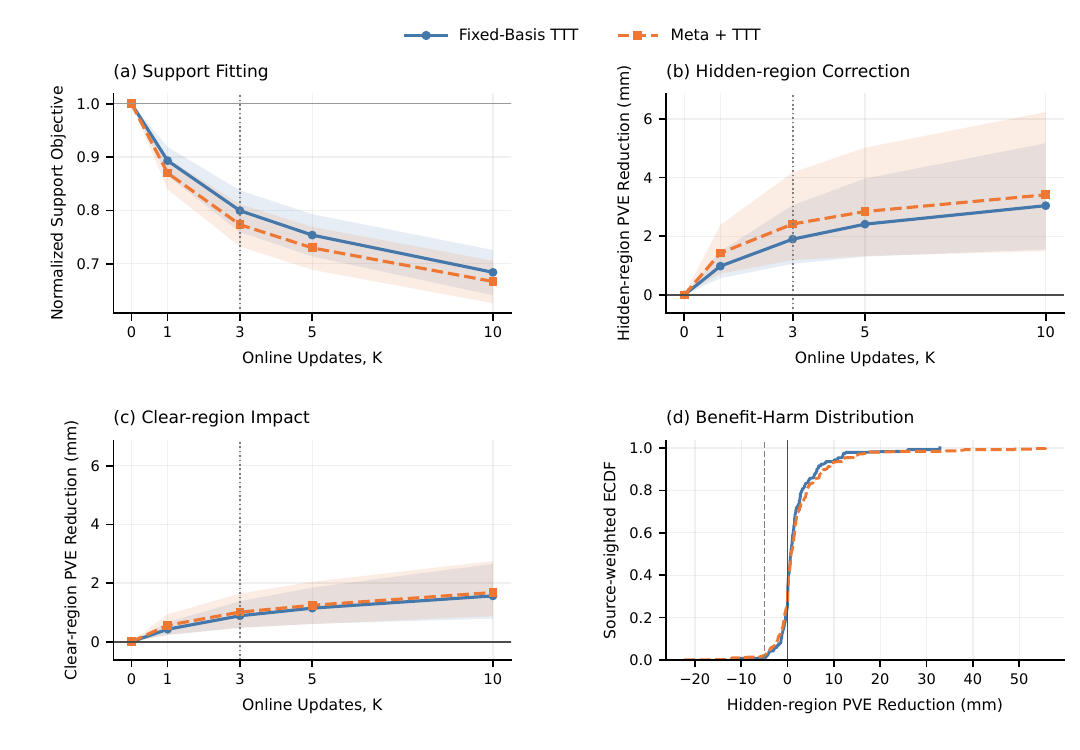}
\caption{\textbf{DuoMo update dynamics.} The panels follow main-paper Figure~\ref{fig:update_dynamics}, with positive PVE gains indicating improvement over Frozen. Bands show source-bootstrap 95\% intervals, and dotted lines mark the three inner-loop updates used during meta-training ($K=3$).}
\label{fig:supp_duomo_updates}
\end{figure*}

Among the three separately evaluated Meta seeds in \cref{fig:supp_seed_curves}, the GENMO model trained with seed 29 has negative Hidden gain at $K=10$.
At $K=10$, Fixed's mean Hidden gain is $-1.146$\,mm and Meta's three-seed mean is 0.261\,mm, with no established positive mean benefit.
These results concern update count, not longer input videos.

\begin{figure*}[t]
\centering
\includegraphics[width=0.96\textwidth]{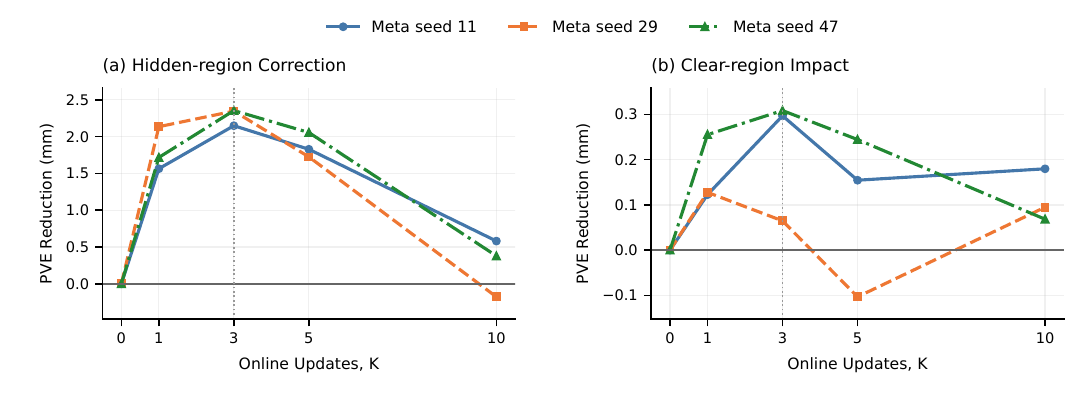}
\includegraphics[width=0.96\textwidth]{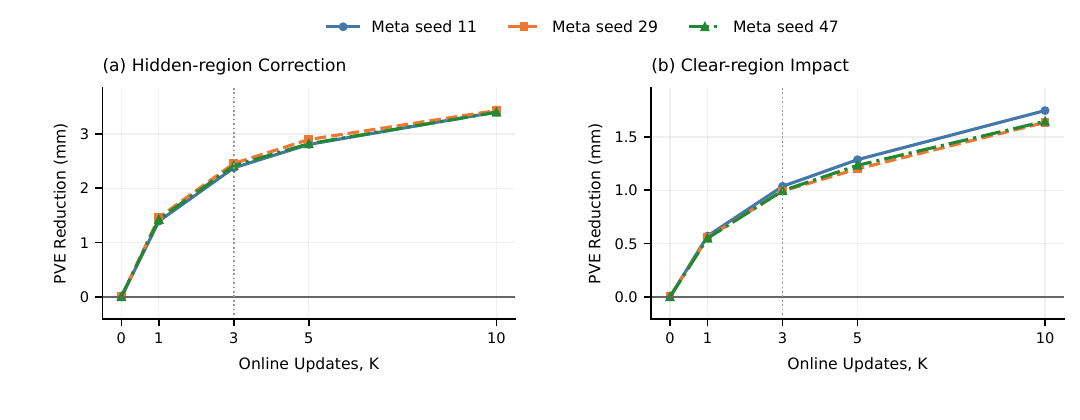}
\caption{\textbf{Meta results by training seed: GENMO (top) and DuoMo (bottom).} Each curve gives source-equal PVE reduction over Frozen from a separately evaluated checkpoint. Dotted lines mark $K=3$.}
\label{fig:supp_seed_curves}
\end{figure*}

\subsection{Qualitative case details}
\label{app:qualitative_details}

Main-paper Figures~\ref{fig:qualitative_main} and~\ref{fig:qualitative_updates} use the meta-trained basis from training seed 11.
Update-count examples hold the frame, supports, basis, and sampling noise fixed along one trajectory.
Cases illustrate behavior after prediction generation, without selecting the default $K=3$ by their ground-truth errors.
BEDLAM RGB is restored only for display.

In the grass-scene frame, Clear PVE rises from 73.953 to 79.636\,mm for DuoMo and from 60.540 to 64.033\,mm for GENMO despite lower Hidden error.
In the rebound example, $K=3\to10$ raises single-frame Hidden PVE from 46.505 to 56.135\,mm and sequence-level Clear PVE from 66.076 to 73.342\,mm, while normalized support loss falls from 0.647 to 0.524.
These cases illustrate local correction and its limits.

\section{Coverage and Failure Accounting}
\label{app:coverage}

\Cref{tab:supp_panel_coverage} gives the main controlled-panel coverage, and \cref{tab:supp_native_coverage} distinguishes the evaluable chunks of each method from those shared by all compared methods.
Configurations with identical counts are grouped only for presentation.

\pagebreak[4]
\begin{table}[H]
\centering
\small
\setlength{\tabcolsep}{3pt}
\begin{tabular}{@{}llrr@{}}
\toprule
Backbone & Configuration & Eval./total & FB/Fail/NA \\
\midrule
\multicolumn{4}{@{}l}{\textit{Development set}}\\
DuoMo & Frozen & 224/224 & 0/0/0 \\
DuoMo & Fixed / Meta & 224/224 & 9/0/0 \\
GENMO & Frozen & 223/224 & 0/1/0 \\
GENMO & Fixed / Meta & 223/224 & 18/1/0 \\
\midrule
\multicolumn{4}{@{}l}{\textit{Held-out source groups}}\\
DuoMo & Frozen & 80/84 & 0/4/0 \\
DuoMo & Fixed / Meta & 80/84 & 10/4/0 \\
GENMO & Frozen & 80/84 & 0/4/0 \\
GENMO & Fixed / Meta & 80/84 & 18/4/0 \\
\bottomrule
\end{tabular}
\caption{\textbf{Controlled-panel coverage.} FB denotes a return to the frozen prediction, Fail an unevaluable condition, and NA an empty metric domain. Cross-seed counts include each affected condition once, with fallbacks included in evaluated outputs.}
\label{tab:supp_panel_coverage}
\end{table}

\noindent\begin{minipage}{\columnwidth}
Development ablations retain default coverage, except ten fallbacks for DuoMo Cross-video.
Support availability is 96.0\% for DuoMo alignment controls, 95.5\% for its Cross-video control, and 91.5\% for GENMO.
State Optimization retains input failures without fallbacks.
\end{minipage}\par

\begin{table}[H]
\centering
\small
\setlength{\tabcolsep}{3pt}
\begin{tabular}{@{}lrrr@{}}
\toprule
Method & \shortstack{Common\\chunks} & \shortstack{Native\\eval./total} & FB/Fail/NA \\
\midrule
WHAM / GVHMR & 204 & 210/210 & 0/0/0 \\
PromptHMR / CameraHMR & 204 & 210/210 & 0/0/0 \\
CycleAdapt & 204 & 207/210 & 0/3/0 \\
DuoMo Frozen & 204 & 209/210 & 0/1/0 \\
DuoMo Fixed / Meta & 204 & 209/210 & 10/1/0 \\
GENMO Frozen & 204 & 207/210 & 0/3/0 \\
GENMO Fixed / Meta & 204 & 207/210 & 1/3/0 \\
\bottomrule
\end{tabular}
\caption{\textbf{EMDB native and common coverage.} Scores use the 204 chunks evaluable for all compared methods out of 210 chunks. Foot Sliding is undefined for chunks with no samples satisfying its contact criterion.}
\label{tab:supp_native_coverage}
\end{table}
\FloatBarrier
\endgroup

\end{document}